\documentclass[11pt,letterpaper]{article}
\usepackage{fontspec,geometry,graphicx,amsmath,amssymb,booktabs,array,multirow}
\usepackage[dvipsnames,table]{xcolor}
\usepackage{float,etoolbox,enumitem,placeins,caption,subcaption,tikz,microtype,xspace}
\usepackage[authoryear,round]{natbib}
\setcitestyle{round,aysep={,},citesep={;},yysep={,}}
\usepackage{flafter}

\usepackage{xurl}

\usepackage{booktabs,amssymb}

\usepackage{pifont}

\usepackage{hyperref}
\newfontfamily\TitleRoundFont{FredokaWide-Regular.ttf}[
  BoldFont=FredokaWide-Bold.ttf]
\newfontfamily\TitleRoundSemi{FredokaWide-SemiBold.ttf}[
  BoldFont=FredokaWide-Bold.ttf]
\newfontface\PMEAuxPalladioB{ReportPalladio-Bold.otf}[]
\newfontface\PMEAuxPalladioI{ReportPalladio-Italic.otf}[]
\newfontface\PMEAuxPalladioBI{ReportPalladio-BoldItalic.otf}[]
\newfontface\PMEAuxRubikB{Rubik-Bold.ttf}[]
\newfontface\PMEAuxRubikI{Rubik-Italic.ttf}[]
\newfontface\PMEAuxRubikBI{Rubik-BoldItalic.ttf}[]
\newfontface\PMEAuxFredokaB{FredokaWide-Bold.ttf}[]

\definecolor{ReportInk}{HTML}{22262C}
\definecolor{ReportTitleInk}{HTML}{14181F}
\definecolor{ReportMuted}{HTML}{666C75}
\definecolor{ReportRule}{HTML}{C6CBD2}
\definecolor{ReportAccent}{HTML}{2369A8}
\definecolor{ReportPanel}{HTML}{F2F2F2}
\definecolor{ReportAbstractInk}{HTML}{333333}

\setlist[itemize]{beginpenalty=10000,leftmargin=1.35em,itemsep=3.5pt,topsep=3pt}

\makeatletter
\renewcommand\normalsize{\@setfontsize\normalsize{10.8}{13.8}%
  \abovedisplayskip 9pt plus 2pt minus 2pt
  \belowdisplayskip 9pt plus 2pt minus 2pt
  \abovedisplayshortskip 3pt plus 2pt
  \belowdisplayshortskip 6pt plus 2pt minus 2pt}
\renewcommand\small{\@setfontsize\small{9}{11.2}}
\renewcommand\footnotesize{\@setfontsize\footnotesize{8.2}{10.2}}
\renewcommand\scriptsize{\@setfontsize\scriptsize{7}{8.2}}

\renewcommand\section{\@startsection{section}{1}{\z@}%
  {-17pt plus -2pt minus -1pt}{5.5pt plus 1pt}%
  {\normalfont\TitleRoundSemi\color{ReportTitleInk}\fontsize{15.5}{19.5}\selectfont}}

\renewcommand\subsection{\@startsection{subsection}{2}{\z@}%
  {-13pt plus -2pt minus -1pt}{4.5pt plus 1pt}%
  {\normalfont\TitleRoundSemi\color{ReportTitleInk}\fontsize{12.6}{16}\selectfont}}

\renewcommand\subsubsection{\@startsection{subsubsection}{3}{\z@}%
  {-10pt plus -2pt minus -1pt}{3.5pt plus 1pt}%
  {\normalfont\TitleRoundSemi\color{ReportTitleInk}\fontsize{10.8}{13.8}\selectfont}}
\makeatother

\usepackage{fontawesome5}

\newcommand{\PMEProjectGlobe}{\raisebox{-.10em}{%
  \begin{tikzpicture}[x=.09em,y=.09em]
  \draw[sharp corners,color=ReportAccent,line width=.058em,line cap=round,line join=round]
    (0,0) circle[radius=.44em] (0,0) ellipse[x radius=.205em,y radius=.44em]
    (0,-4.9)--(0,4.9) (-4.9,0)--(4.9,0)
    (-4.2,2.4) .. controls (-2.1,1.9) and (2.1,1.9) .. (4.2,2.4)
    (-4.2,-2.4) .. controls (-2.1,-1.9) and (2.1,-1.9) .. (4.2,-2.4);
  \end{tikzpicture}}}

\newcommand{\PMEHeaderLinks}{%
  \hypersetup{urlcolor=ReportAccent}%
  {\sffamily\bfseries\fontsize{9.6}{11.5}\selectfont\color{ReportAccent}%
    \href{https://r1234chen.github.io/PuzzleMixEscape/}{\PMEProjectGlobe\hspace{.34em}Project Page}\hspace{1.6em}%
    \href{https://github.com/r1234chen/PuzzleMixEscape}{\faGithub\hspace{.34em}Code}\hspace{1.6em}%
    \href{https://huggingface.co/datasets/r1234chen/PuzzleMixEscape}{\faDatabase\hspace{.34em}Dataset}%
  }}

\newcommand{\PMEFloatLink}[2]{{\hypersetup{linkcolor=ReportAccent}\hyperref[#1]{\mbox{#2}}}}

\hypersetup{
  pdftitle={PuzzleMixEscape: Let Multimodal Large Language Models Explore, Think, and Act},
  pdfauthor={Ran Chen, Haodong Wang, Haojian Huang},
  colorlinks=true,
  citecolor=ReportAccent,
  linkcolor=ReportAccent,
  urlcolor=ReportAccent
}
\begin{document}
\normalsize\raggedbottom
\noindent\begin{tikzpicture}
\node[fill=ReportPanel,rounded corners=12pt,inner sep=0pt] {%
\begin{minipage}{\linewidth}
\vspace*{14pt}\hspace*{15pt}\begin{minipage}{\dimexpr\linewidth-30pt\relax}
  \begin{minipage}[c]{0.78\linewidth}
    \raggedright\TitleRoundSemi\bfseries\color{ReportTitleInk}\fontsize{18.2}{22.5}\selectfont
    PuzzleMixEscape: Let Multimodal Large Language Models Explore, Think, and Act
  \end{minipage}\hfill%
  \begin{minipage}[c]{0.195\linewidth}
    \centering
    \includegraphics[width=\linewidth]{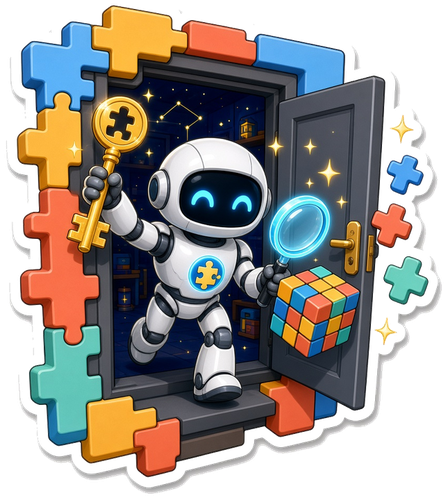}
  \end{minipage}\par
  \vspace{9pt}
  {\raggedright\sffamily\bfseries\color{ReportTitleInk}\fontsize{10.2}{13.2}\selectfont
    Ran Chen\textsuperscript{1},\enspace Haodong Wang\textsuperscript{2},\enspace Haojian Huang\textsuperscript{1,3,*}\par}
  \vspace{5pt}
  {\raggedright\sffamily\color{ReportAbstractInk}\fontsize{9.1}{11.8}\selectfont
    \textsuperscript{1}The University of Hong Kong\qquad
    \textsuperscript{2}Shanghai Jiao Tong University\par
    \textsuperscript{3}The Hong Kong University of Science and Technology (Guangzhou)\par
    \textsuperscript{*}Corresponding author.\par}
  \vspace{7pt}
  {\raggedright\PMEHeaderLinks\par}
  \vspace{8pt}
  {\sffamily\color{ReportAbstractInk}\fontsize{9.3}{12.2}\selectfont
    As multimodal large language models (MLLMs) move from static perception into embodied agents, they must do more than interpret a curated frame: they must actively explore an environment, synthesize scattered clues, and act reliably as their own interventions reshape the world. Yet existing benchmarks rarely disentangle whether an agent fails to \emph{find} evidence, \emph{reason} over it, or \emph{execute} multi-stage dependencies. We introduce \textbf{PuzzleMixEscape}, an interactive 3D escape-room benchmark of 94 levels spanning six core capabilities and four difficulty tiers that cross exploration scope with puzzle complexity. Across six frontier MLLMs, we uncover a striking \emph{knowing--doing chasm}: models readily solve standalone puzzles—and reach up to 81.8\% escape rates when clues are localized—yet collapse to 9.1\% when complex puzzles must be solved alongside extensive exploration, whereas human players escape every level. Trajectory diagnostics show that models usually locate key clues and act purposefully, but struggle to perceive failed physical actions visually and to sustain multi-stage plans. To mitigate long-horizon state loss, we propose \textbf{CoordMem}, an evidence-grounded memory architecture that decouples memory curation from action selection; selectively surfacing task-relevant context lifts escape rate by +4.2\%, whereas dumping full memory yields zero gain.
\par}
\end{minipage}\par\vspace*{14pt}
\end{minipage}};
\end{tikzpicture}\par\vspace{4pt}
\section{Introduction}
\label{sec:intro}

Multimodal large language models (MLLMs) have achieved remarkable proficiency on static visual and multimodal understanding~\citep{lmrm_survey,hu2024_mac_survey}, motivating their rapid adoption as decision-making cores for interactive and robotic agents~\citep{lma_survey,huang2026_icl_robots,huang2026_eaa}. Embodied problem solving, however, differs fundamentally from answering questions over curated images or videos. In the physical world, the evidence needed for a decision is rarely handed to the agent upfront. Instead, an embodied model must close a multi-step perception--reasoning--action loop: navigating to uncover occluded clues, integrating partial views over time, executing operations whose preconditions can fail, and adapting its plan as actions reshape the world.

\begin{figure}[t]
    \centering
    \captionsetup{skip=2pt,hypcap=false}
    \includegraphics[width=\linewidth]{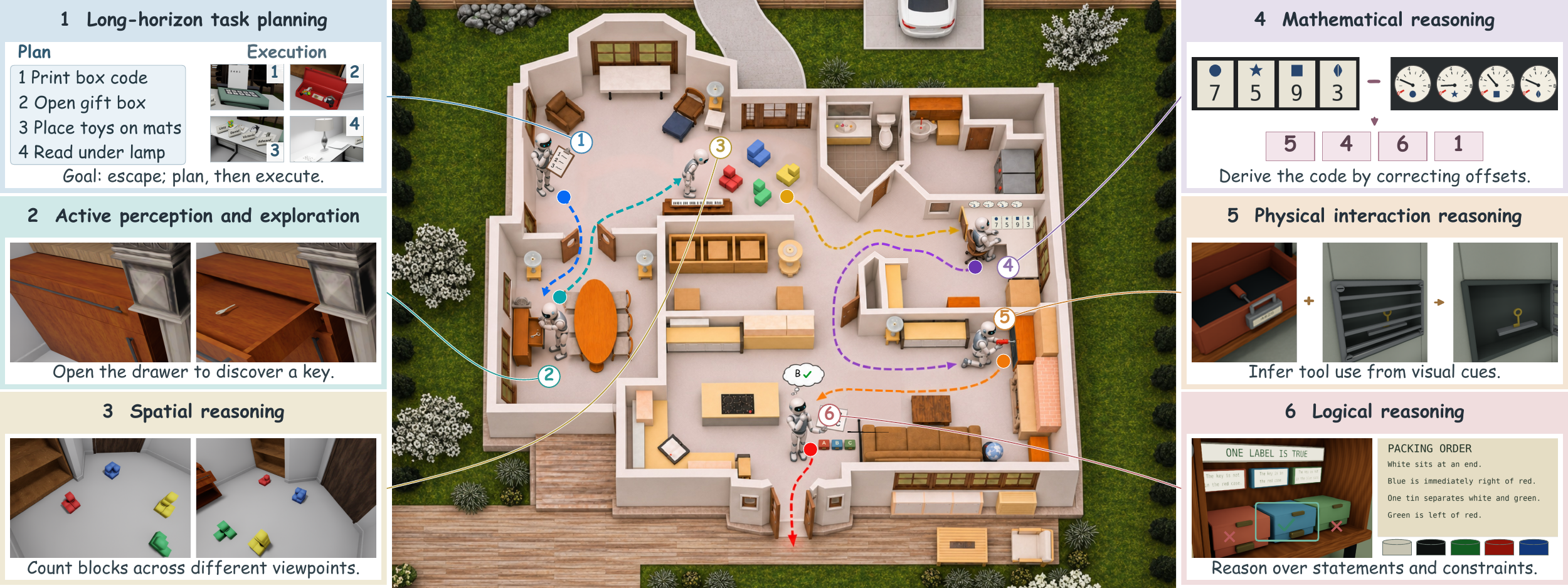}
    \caption{Overview of PuzzleMixEscape, an embodied escape-room benchmark spanning six capability dimensions. Representative puzzles illustrate how agents acquire and combine clues, reason about puzzle mechanisms, and interact with objects to progress toward escape. Individual levels may require multiple capabilities.}
    \captionsetup{hypcap=true}
    \label{fig:overview}
\end{figure}

Existing benchmarks illuminate only isolated slices of this loop. One line of work probes spatial understanding and puzzle reasoning over pre-supplied videos, multi-view sets, or static diagrams~\citep{puzzleworld,vgrp_bench,vsi_bench,mmsi_bench}, measuring final-answer accuracy without testing whether a model can actively acquire missing evidence. A second line situates models in interactive or stress-tested embodied scenes~\citep{embodiedeval,spatialworld,embodiedbench,wu2026_robostress,huang2026_eaa}, requiring agents to shift viewpoints, manipulate objects to expose hidden states~\citep{esi_bench}, or maintain streaming memory across sequential observations~\citep{s3_bench,zhang2026_worldlines}. Yet these evaluations seldom vary \emph{exploration demand} and \emph{reasoning complexity} independently, leaving a central question unanswered: when frontier MLLMs fail in embodied tasks, do they lack the underlying reasoning ability, or do they break down when reasoning must be coupled with autonomous search and multi-stage physical execution?

Escape rooms offer an unusually revealing testbed for this question. Escaping a room forces active exploration, cross-modal clue integration, diverse forms of deductive and numerical reasoning, and stateful tool interaction to work in concert: a clue overlooked in one room stalls a mechanism in another, and a single misexecuted prerequisite can derail an entire solution chain. Prior escape-room benchmarks capture valuable facets of this challenge but leave critical gaps. Text-only suites evaluate tool composition without visual discovery~\citep{agentescape,escapebench}; image-based suites test visual clue reading but restrict navigation to discrete, pre-rendered viewpoints~\citep{flashadventure,visescape}; and existing 3D interactive suites primarily vary surface prop dependencies and cue conditions rather than spanning genuinely diverse puzzle mechanisms~\citep{mm_escape4d,mm_escape}.

To bridge this gap, we introduce \textbf{PuzzleMixEscape}, an interactive 3D escape-room benchmark built in OmniGibson that unifies six capability dimensions—active perception and exploration, spatial reasoning, physical interaction reasoning, long-horizon task planning, numerical and mathematical reasoning, and logical and commonsense reasoning—within a single embodied environment (\PMEFloatLink{fig:overview}{Figure~\ref*{fig:overview}}). Each of its 94 levels places an agent in first-person view and requires it to explore rooms, inspect objects, piece together distributed clues, operate devices, and carry intermediate discoveries across dependent stages until the exit unlocks. Crucially, levels differ in their \emph{underlying puzzle mechanisms} rather than superficial reskins of rooms or passcodes, preventing template memorization. By crossing exploration scope with puzzle complexity across four structured difficulty groups (\textit{Easy}, \textit{Medium-A}, \textit{Medium-B}, and \textit{Hard})—and pairing task outcomes with fine-grained interaction, intent, visual-feedback, and format-control diagnostics—PuzzleMixEscape pinpoints not only \emph{whether} models fail, but \emph{where and why} they get stuck.

Our evaluation of six frontier MLLMs reveals a stark \emph{knowing--doing chasm}. On standalone math and logic puzzles, models are near-ceiling when presented as text (97.9\%) or images (95.4\%), yet drop to 54.3\% when the very same puzzles are embedded in interactive rooms. Across difficulty tiers, the strongest model, GPT-6-astra, escapes 97.4\% of Easy levels and GPT-6.1-sol escapes 81.8\% of Medium-B levels when clues are localized; however, when complex puzzles are paired with extensive multi-room exploration on Hard levels, every model collapses—peaking at just 9.1\% escape rate against 100.0\% for human players. Trajectory and ablation analyses show that models are neither clueless nor acting randomly: failed runs still reach key clue regions and maintain over 85\% intent--outcome consistency, yet they linger nearly twice as long around clues, miss 42.1--71.1\% of visually observable action failures when textual error messages are withheld, and lose coherence across interdependent stages. Motivated by these long-horizon memory bottlenecks, we further introduce \textbf{CoordMem}, a decoupled memory framework that separates evidence-grounded memory curation from action selection and selectively surfaces step-relevant context to the solver.

Our contributions are threefold:
\begin{itemize}
\item \textbf{Unified 3D Escape-Room Benchmark.} We present \textbf{PuzzleMixEscape}, comprising 94 validated 3D levels and 3,081 object instances across four factorial difficulty groups and six capabilities, unifying active exploration, diverse reasoning, and multi-stage interaction.
\item \textbf{Scalable Construction Pipeline and Decoupled Selective Memory.} We establish a four-stage, human-validated pipeline that turns public escape-room puzzle mechanisms into interactive 3D tasks with reference solutions, and introduce \textbf{CoordMem}, decoupling memory curation from action selection to lift escape rate by +4.2 points via selective context.
\item \textbf{Diagnostic Evaluation of Frontier MLLMs.} Benchmarking six leading MLLMs alongside human baselines exposes a widening performance cliff from 97.4\% (Easy) and 81.8\% (Medium-B) down to 9.1\% (Hard), revealing that sustaining multi-stage progress, grounding physical preconditions, and visually recognizing failed actions—rather than isolated puzzle solving—are the defining bottlenecks of embodied MLLMs.
\end{itemize}

\section{Related Work}
\label{sec:related_work}

\begin{table*}[!t]
\centering
\caption{\textbf{Comparison with representative benchmarks across six capability dimensions.} \textit{PuzzleMixEscape} combines autonomous 3D exploration, diverse puzzle mechanisms, and multi-stage dependencies within interactive escape tasks.}
\label{tab:benchmark_capabilities}
\begingroup
\definecolor{benchmarkYesGreen}{HTML}{439A3E}
\definecolor{benchmarkNoRed}{HTML}{EC6862}
\newcommand{\benchYes}{\textcolor{benchmarkYesGreen}{\ensuremath{\checkmark}}}
\newcommand{\benchNo}{\textcolor{benchmarkNoRed}{\ensuremath{\times}}}
\small
\setlength{\tabcolsep}{4pt}
\renewcommand{\arraystretch}{1.0}
\newsavebox{\benchmarktablebox}
\sbox{\benchmarktablebox}{%
\begin{tabular*}{\textwidth}{@{\extracolsep{\fill}}l*{6}{c}@{}}
\toprule
\textbf{Benchmark} & \textbf{Explore} & \textbf{Spatial} & \textbf{Physics} & \textbf{Plan} & \textbf{Math} & \textbf{Logic} \\
\midrule
RoboSpatial~\citep{robospatial} & \benchNo & \benchYes & \benchNo & \benchNo & \benchNo & \benchNo \\
VSI-Bench~\citep{vsi_bench} & \benchNo & \benchYes & \benchNo & \benchNo & \benchNo & \benchNo \\
PhysBench~\citep{physbench} & \benchNo & \benchYes & \benchNo & \benchNo & \benchYes & \benchNo \\
MMSI-Bench~\citep{mmsi_bench} & \benchNo & \benchYes & \benchNo & \benchNo & \benchYes & \benchNo \\
PhyBlock~\citep{phyblock} & \benchNo & \benchYes & \benchYes & \benchNo & \benchNo & \benchNo \\
EXPRESS-Bench~\citep{express_bench} & \benchYes & \benchYes & \benchNo & \benchNo & \benchNo & \benchNo \\
AgentEscapeBench~\citep{agentescape} & \benchNo & \benchNo & \benchNo & \benchYes & \benchYes & \benchYes \\
Big Escape Benchmark~\citep{big_escape} & \benchNo & \benchYes & \benchNo & \benchNo & \benchYes & \benchYes \\
ESPIRE~\citep{espire} & \benchNo & \benchYes & \benchYes & \benchNo & \benchYes & \benchNo \\
MM-Escape~\citep{mm_escape} & \benchYes & \benchYes & \benchYes & \benchNo & \benchNo & \benchNo \\
ESI-Bench~\citep{esi_bench} & \benchYes & \benchYes & \benchYes & \benchNo & \benchNo & \benchNo \\
SpatialWorld~\citep{spatialworld} & \benchYes & \benchYes & \benchYes & \benchNo & \benchNo & \benchNo \\
CHAIN~\citep{chain} & \benchNo & \benchYes & \benchYes & \benchYes & \benchNo & \benchNo \\
RoboCasa365~\citep{robocasa365} & \benchNo & \benchYes & \benchYes & \benchYes & \benchNo & \benchNo \\
RoboMemArena~\citep{robomemarena} & \benchNo & \benchYes & \benchYes & \benchYes & \benchNo & \benchNo \\
WorldLines~\citep{zhang2026_worldlines} & \benchNo & \benchYes & \benchYes & \benchYes & \benchNo & \benchNo \\
VisEscape~\citep{visescape} & \benchNo & \benchYes & \benchYes & \benchNo & \benchYes & \benchYes \\
FlashAdventure~\citep{flashadventure} & \benchNo & \benchYes & \benchYes & \benchYes & \benchNo & \benchYes \\
EvoEmpirBench~\citep{evoempirbench} & \benchNo & \benchYes & \benchYes & \benchYes & \benchNo & \benchYes \\
EmbodiedEval~\citep{embodiedeval} & \benchYes & \benchYes & \benchYes & \benchNo & \benchYes & \benchNo \\
EmbodiedBench~\citep{embodiedbench} & \benchYes & \benchYes & \benchYes & \benchYes & \benchNo & \benchNo \\
MM-Escape4D~\citep{mm_escape4d} & \benchYes & \benchYes & \benchYes & \benchYes & \benchNo & \benchNo \\
EscapeBench~\citep{escapebench} & \benchNo & \benchYes & \benchYes & \benchYes & \benchYes & \benchYes \\
VLABench~\citep{vlabench} & \benchNo & \benchYes & \benchYes & \benchYes & \benchYes & \benchYes \\
\midrule
\textbf{PuzzleMixEscape (Ours)} & \benchYes & \benchYes & \benchYes & \benchYes & \benchYes & \benchYes \\
\bottomrule
\end{tabular*}%
}
\typeout{BENCHMARK_TABLE_WIDTH=\the\wd\benchmarktablebox}
\typeout{BENCHMARK_TABLE_HEIGHT=\the\ht\benchmarktablebox}
\typeout{BENCHMARK_TABLE_DEPTH=\the\dp\benchmarktablebox}
\typeout{BENCHMARK_TEXT_WIDTH=\the\textwidth}
\usebox{\benchmarktablebox}
\par
\begin{minipage}{\textwidth}
\footnotesize\noindent\textit{Note:} \textbf{Explore:} Acquiring clues through navigation and inspection in 3D scenes. \textbf{Spatial:} Reasoning about spatial relations, geometry, and transformations. \textbf{Physics:} Reasoning about tool use, feasible interactions, and object-state changes. \textbf{Plan:} Coordinating dependent subgoals and reusing earlier clues or items. \textbf{Math:} Deriving numerical results from clues. \textbf{Logic:} Inferring solutions from rules, constraints, and commonsense.
\end{minipage}
\endgroup
\end{table*}

\begingroup

\noindent\textbf{Spatial and Visual Reasoning Benchmarks.} Evaluating whether multimodal models understand 3D structure and physical relations began with single-view attribute and relational question answering~\citep{gqa,clevr,vsr}. Recent benchmarks progress toward metric 3D properties such as depth, distance, and orientation~\citep{spatialrgpt,omnispatial,threed_sr,spar_bench}, geometric and structural constraints~\citep{mathspatial,solidgeo,ssi_bench}, and robustness under physical visual stress such as occlusion, lighting shifts, and viewpoint perturbations~\citep{wu2026_robostress}. To move beyond single frames, multi-view fusion and multi-image benchmarks require integrating evidence across viewpoints~\citep{huang2025_tuned,viewspatial,mindcube,mmsi_bench}, while video benchmarks test temporal spatial tracking and missing-dependency recovery~\citep{mmsi_video,vsi_bench,cambrian_s,huang2026_ffr}. While these suites sharpen perception and passive spatial inference, observations are supplied upfront, leaving autonomous exploration and physical state manipulation untested.

\noindent\textbf{Active Exploration and Embodied Agent Benchmarks.} A parallel body of work embeds models inside interactive scenes where evidence must be actively sought. Early embodied question answering required navigating indoor layouts to locate visual answers~\citep{embodiedqa,express_bench,openeqa,gordon_iqa}. Newer benchmarks target exploration strategy directly—measuring active viewpoint selection, spatial belief construction, and streaming memory~\citep{tvrbench,s3_bench,theory_space,spatialscout}—or require physical manipulation to uncover occluded states and coordinate long-horizon household behaviors~\citep{spatialworld,esi_bench,sapave,coin,robomemarena}. Comprehensive suites such as Embodied Agent Arena~\citep{huang2026_eaa} evaluate frontier VLMs across geometry, spatial reasoning, affordance, planning, and manipulation, while WorldLines~\citep{zhang2026_worldlines} probes long-horizon stateful memory over temporally extended traces. Acquiring evidence or executing atomic skills, however, is only half the challenge: escape-room problem solving further demands synthesizing multi-modal clues under novel rules and propagating intermediate deductions across dependent physical stages.

\noindent\textbf{Puzzle and Escape-Room Benchmarks.} Puzzle suites test rule induction and multi-constraint or structural dependency deduction across text~\citep{logiqa,brainteaser,zebralogic,du2025_dependeval}, structured visual grids~\citep{vgrp_bench,visualpuzzles,visulogic}, and cross-modal puzzlehunts~\citep{puzzleworld,big_escape,enigmaeval}. Interactive puzzle environments further couple deduction with closed-loop execution and dynamic spatial verification~\citep{arc_agi3,spatial_gym,ivispar,vlatim,chain,evoempirbench}. Escape-room benchmarks unify clue reading and staged execution, spanning text-only tool reasoning~\citep{agentescape,escapebench}, discrete-view visual adventures~\citep{flashadventure,visescape}, and 3D/4D interactive rooms~\citep{mm_escape,mm_escape4d}. Yet existing escape suites rarely pair open 3D exploration with a broad spectrum of mathematical, logical, spatial, and physical puzzle mechanisms.

\noindent\textbf{Systematic Comparison across Benchmark Stacks.} \PMEFloatLink{tab:benchmark_capabilities}{Table~\ref*{tab:benchmark_capabilities}} orders representative benchmarks by ascending capability coverage, exposing a persistent structural divide across four technical stacks. \emph{Passive spatial and physical perception suites}~\citep{robospatial,vsi_bench,physbench,mmsi_bench,phyblock,espire} evaluate geometric, metric, or physical-property inference over pre-supplied views, leaving active evidence gathering and multi-step execution untested. \emph{Text-, grid-, and discrete-view puzzle suites}~\citep{agentescape,big_escape,visescape,flashadventure,evoempirbench,escapebench} stress rule induction, numerical deduction, and multi-stage planning, yet abstract away free-form 3D navigation and continuous scene grounding. \emph{Manipulation and stateful planning suites}~\citep{chain,robocasa365,robomemarena,zhang2026_worldlines,vlabench} advance precondition-aware control and long-horizon state tracking within bounded workspaces or supplied traces, without combining open 3D clue discovery and cross-modal puzzle synthesis. Conversely, \emph{active 3D exploration suites}~\citep{express_bench,mm_escape,esi_bench,spatialworld,embodiedeval,embodiedbench,mm_escape4d} embed agents inside navigable indoor scenes, but emphasize spatial search or routine skill chains over diverse mathematical and logical deduction. Taken together, no existing stack simultaneously couples autonomous 3D exploration with full-spectrum mathematical, logical, spatial, and physical reasoning—the gap PuzzleMixEscape is built to close.

\noindent\textbf{Embodied Agent Harnesses, Skill Coordination, and Memory.} Growing evidence suggests that bridging frontier MLLMs from perception to reliable action depends critically on runtime interfaces, verification, and structured memory~\citep{huang2026_icl_robots}. Recent robot-use agent harnesses augment VLMs with callable 3D perception tools~\citep{li2026_k1}, verification-gated affordance routing~\citep{huang2026_a_harness}, calibrated visual action rehearsal~\citep{zhang2026_waa}, evolvable policy APIs~\citep{li2026_racap}, and counterfactual skill-family coordination~\citep{zhou2026_roboaware}. In parallel, observation-level context repair~\citep{huang2026_ffr} and typed episodic memory~\citep{zhang2026_worldlines} demonstrate that surfacing compact, causal evidence outperforms naive context accumulation. PuzzleMixEscape complements these manipulation-centric systems by exposing how exploration scope and multi-stage reasoning dependencies interact, directly motivating our decoupled, selective memory framework, CoordMem.

\begin{figure*}[t]
    \centering
    \includegraphics[width=\textwidth]{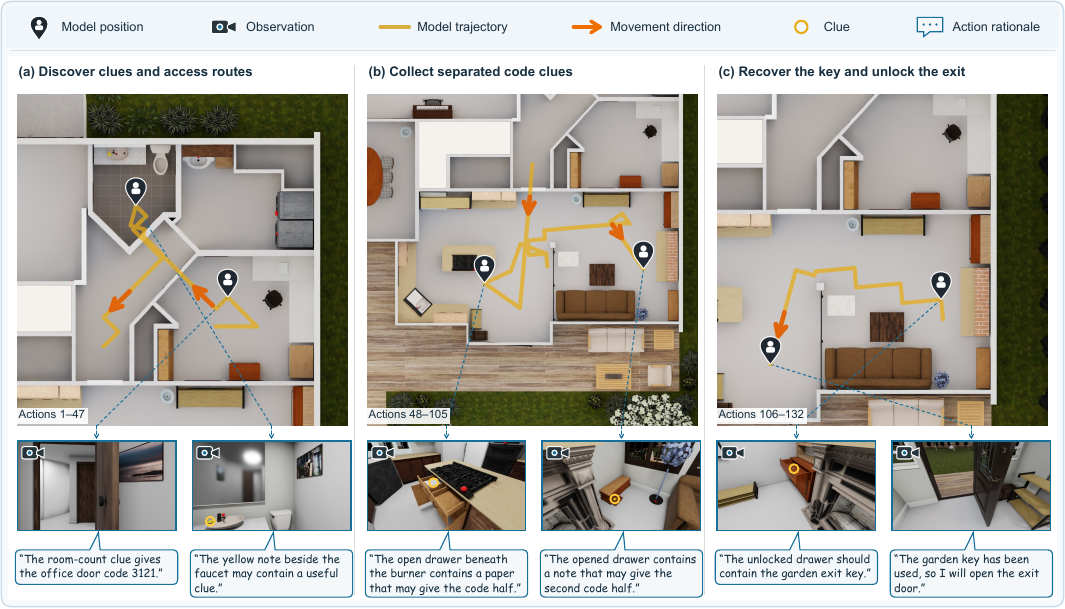}
    \caption{A representative trajectory of GPT-6.1-sol in PuzzleMixEscape: (a) discovering clues and unlocking doors, (b) collecting code clues across rooms, and (c) retrieving the key and opening the exit.}
    \label{fig:trajectory}
\end{figure*}

\par
\endgroup

\section{PuzzleMixEscape}
\label{sec:approach}

\subsection{Task Design}
\begingroup

\noindent\textbf{Task Setting.} In each level of PuzzleMixEscape, an agent spawns inside a 3D indoor scene with a first-person RGB observation and must uncover a way to escape. Rather than selecting answers from a fixed menu, the agent actively navigates rooms, rotates its view, inspects surfaces and containers, collects items, and operates mechanisms to test hypotheses and unlock the door.

\noindent\textbf{Exploration Difficulty.} Exploration difficulty captures the spatial effort needed to discover and reach decision-relevant clues and objects. In low-exploration levels, key evidence is concentrated within a compact area; in high-exploration levels, clues and interactive devices are dispersed across connected rooms that the agent must systematically search and revisit whenever locked spaces open or new items emerge.

\noindent\textbf{Puzzle Complexity.} Puzzle complexity governs the reasoning depth required once relevant evidence has been found. Simpler puzzles can be resolved by applying a single clue directly, whereas complex puzzles demand cross-referencing distributed clues, deploying tools under specific physical conditions, or carrying intermediate results forward across multi-step prerequisite chains.

\noindent\textbf{Factorial Difficulty Groups.} Crossing exploration difficulty with puzzle complexity yields four structured tiers: \textit{Easy} (limited exploration, simple puzzles), \textit{Medium-A} (extensive exploration, simple puzzles), \textit{Medium-B} (limited exploration, complex puzzles), and \textit{Hard} (extensive exploration, complex puzzles). This factorial organization isolates whether performance degrades because an agent cannot locate distributed evidence, cannot solve harder deductions, or breaks down when both demands interact. \PMEFloatLink{fig:trajectory}{Figure~\ref*{fig:trajectory}} illustrates a representative multi-room escape trajectory.

\par
\endgroup

\subsection{Benchmark Construction}
\begingroup

As summarized in \PMEFloatLink{fig:construction}{Figure~\ref*{fig:construction}}, we construct PuzzleMixEscape through a four-stage pipeline designed to preserve genuine mechanism diversity and physical verifiability.

\noindent\textbf{Puzzle Collection.} We curate puzzle designs from publicly available escape-room walkthroughs and solution guides, extracting each puzzle's constituent clues, interpretive rules, required tools or devices, and causal solution steps. Crucially, we categorize puzzles by their underlying information structure and reasoning rules rather than surface appearances or numeric passcodes, ensuring authentic diversity across levels.

\begin{figure*}[t]
    \centering
    \includegraphics[width=.492\textwidth,viewport=20.1 328.5 232.2 434.5,clip]{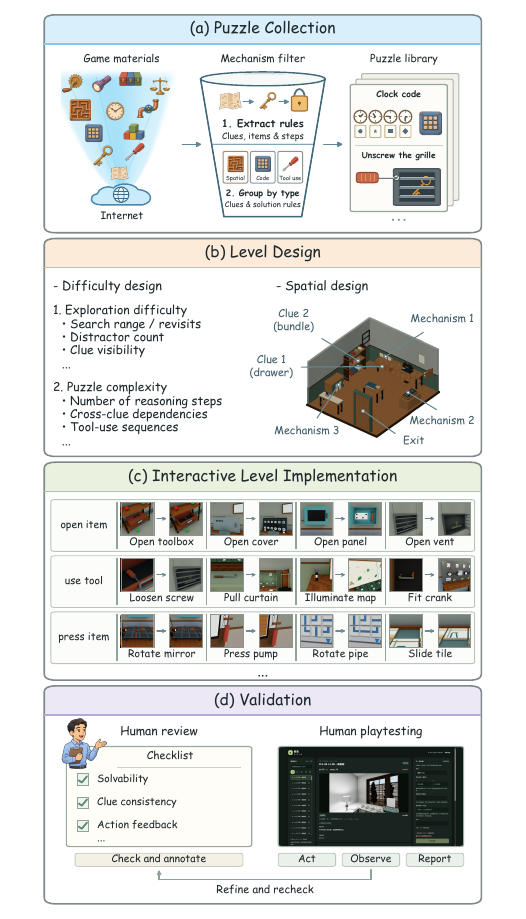}\hfill%
    \includegraphics[width=.492\textwidth,viewport=20.1 221.2 232.2 327.2,clip]{figures/escape3dbench_construction.pdf}\par\smallskip
    \includegraphics[width=.492\textwidth,viewport=20.1 113.8 232.2 219.8,clip]{figures/escape3dbench_construction.pdf}\hfill%
    \includegraphics[width=.492\textwidth,viewport=20.1 6.4 232.2 112.4,clip]{figures/escape3dbench_construction.pdf}\par
    \caption{Construction process of PuzzleMixEscape.}
    \label{fig:construction}
\end{figure*}

\noindent\textbf{Level Design.} Guided by the target exploration difficulty and puzzle complexity, we compose puzzle mechanisms into a structured specification defining the spawn pose, traversable zones, object and clue placements, initial lock states, and escape conditions. For multi-stage levels, the specification explicitly encodes every prerequisite and downstream state transition.

\noindent\textbf{Interactive Level Implementation.} Each level is instantiated inside an OmniGibson indoor scene augmented with task-specific props, containers, locks, and interactive mechanisms. The environment maps agent-selected 2D image coordinates directly to 3D scene objects and enforces physical preconditions—including line-of-sight visibility, interaction reach, container open/closed state, and puzzle prerequisites—before executing any command. Valid operations update the simulator state and return updated first-person observations alongside environment feedback.

\noindent\textbf{Human Validation.} To ensure fairness and solvability, 18 human volunteers playtested and audited every level. Reviewers verified the visual legibility of textual and symbolic clues, confirmed that required objects and state changes were clearly observable from accessible viewpoints, checked that valid and invalid actions produced accurate feedback, and completed end-to-end playthroughs from start to exit. Full validation protocols are documented in Appendix~\ref{app:level-validation}.

\par
\endgroup

\subsection{Dataset Statistics}

\begin{figure*}[t]
    \centering
    \begingroup
    \dimen0=0.93\textwidth
    \setlength{\unitlength}{\dimexpr\dimen0/2475\relax}
    \begin{picture}(2475,519)
        \put(0,0){\includegraphics[width=0.93\textwidth,trim=0 17bp 0 25bp,clip]{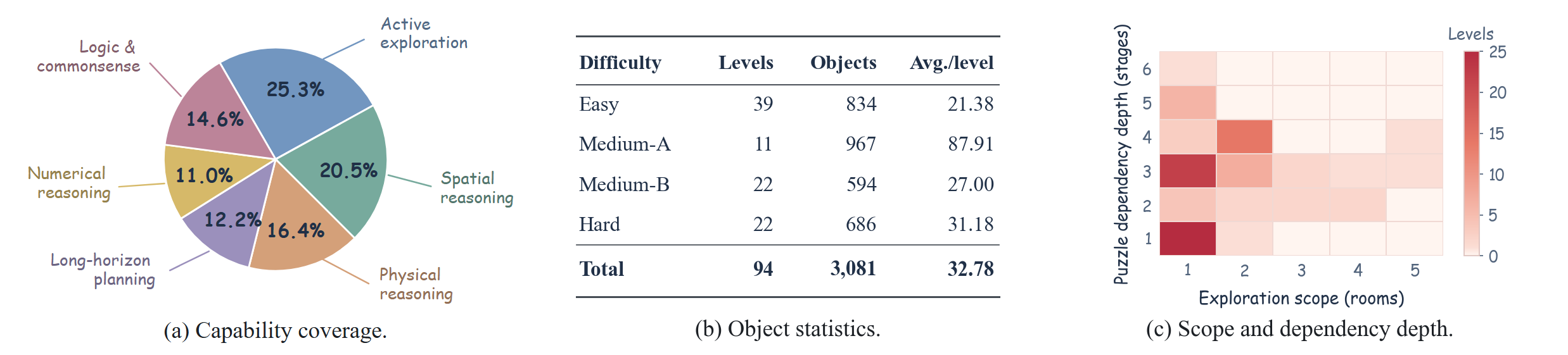}}
        \put(257,114){\includegraphics[width=355\unitlength]{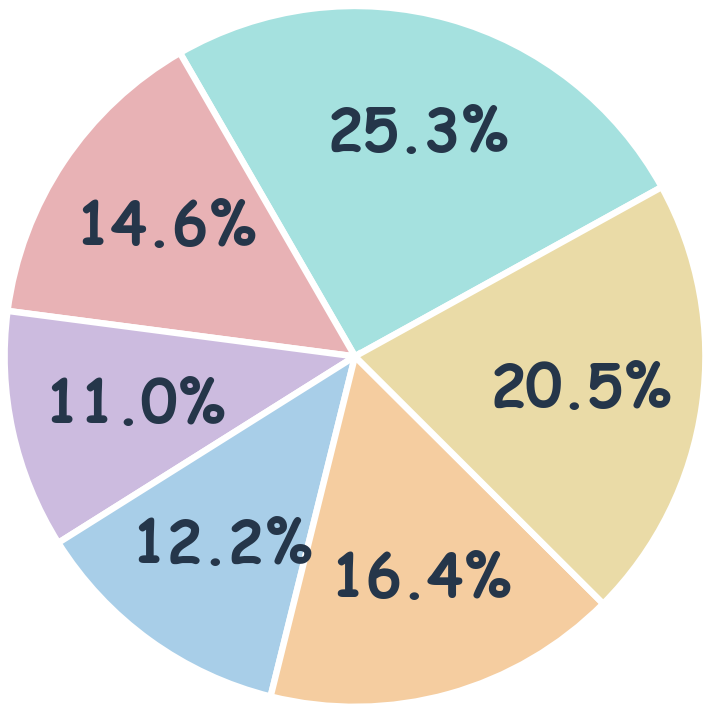}}
        \put(40,58){\includegraphics[width=775\unitlength]{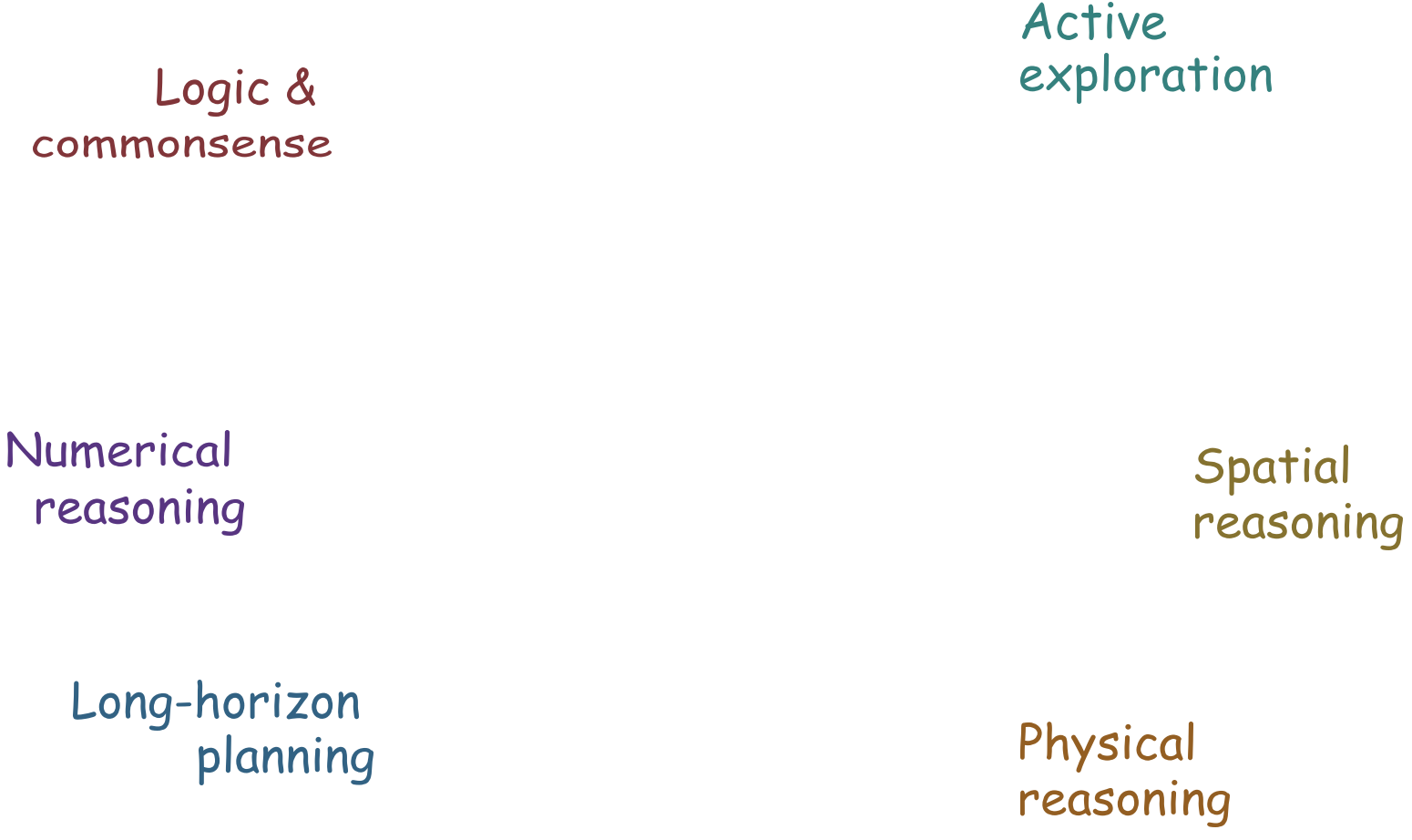}}
        \put(0,1){\color{white}\rule{2475\unitlength}{43\unitlength}}
        \put(875,50){\color{white}\rule{740\unitlength}{469\unitlength}}
        \put(1243,52){\makebox(0,0)[b]{\includegraphics[width=720\unitlength]{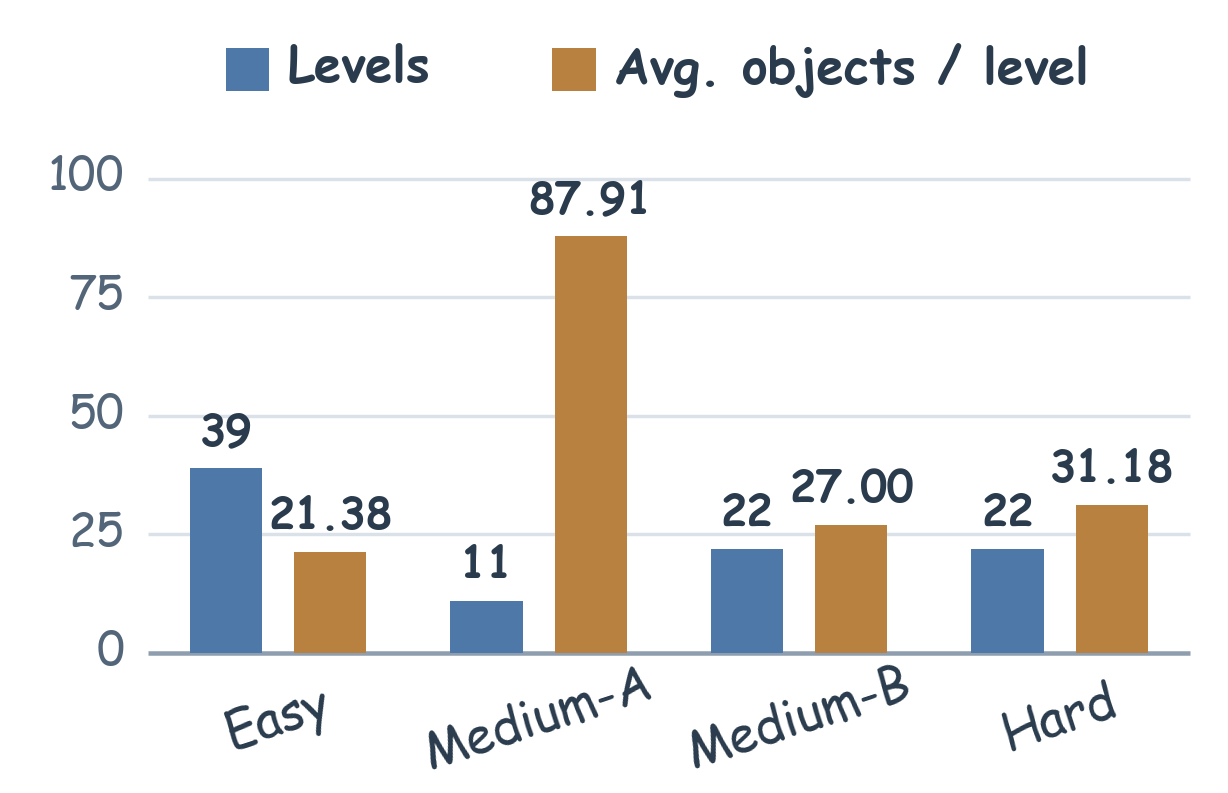}}}
        \put(1887,53){\color{white}\rule{342\unitlength}{37\unitlength}}
        \put(2054,57){\makebox(0,0)[b]{\includegraphics[height=5.15pt]{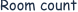}}}
        \put(434,10){\makebox(0,0)[b]{\normalfont\fontsize{7}{8}\selectfont (a) Distribution of puzzle categories.}}
        \put(1243,10){\makebox(0,0)[b]{\normalfont\fontsize{7}{8}\selectfont (b) Levels and objects by difficulty.}}
        \put(2068,10){\makebox(0,0)[b]{\normalfont\fontsize{7}{8}\selectfont (c) Room count vs.\ dependency depth.}}
    \end{picture}
    \endgroup
    \caption{Task categories and structural statistics of PuzzleMixEscape across 94 levels and 3,081 object instances.}
    \label{fig:benchmark_statistics}
\end{figure*}

PuzzleMixEscape consists of 94 interactive 3D levels spanning four difficulty tiers and six capability dimensions. Because complex levels frequently engage multiple skills simultaneously, \PMEFloatLink{fig:benchmark_statistics}{Figure~\ref*{fig:benchmark_statistics}(a)} reports each capability's share across all assigned puzzle labels. \PMEFloatLink{fig:benchmark_statistics}{Figure~\ref*{fig:benchmark_statistics}(b)} details level and object counts across difficulty groups; in total, the benchmark contains 3,081 interactive and scene object instances, averaging 32.8 objects per level. \PMEFloatLink{fig:benchmark_statistics}{Figure~\ref*{fig:benchmark_statistics}(c)} further maps exploration scope—measured by the number of distinct rooms required to solve a level—against puzzle dependency depth, defined as the length of the longest prerequisite chain, demonstrating broad coverage from compact single-stage rooms to multi-room, multi-stage chains.

\subsection{Evaluation Protocol}
\label{sec:evaluation_protocol}

To diagnose not only whether an agent escapes but also how it explores, grounds interactions, responds to failures, and spends compute, we evaluate 16 metrics organized into four complementary suites (formal equations appear in Appendix~\ref{app:evaluation-metrics}).

\noindent\textbf{Task Metrics.} We quantify overall completion, partial progress, and hint responsiveness via five metrics:
\ding{172}~\textit{Escape Rate (ER)}, the fraction of evaluated levels successfully escaped;
\ding{173}~\textit{Checkpoint Coverage (CC)}, the mean fraction of predefined progress checkpoints reached per level, granting full credit upon escape;
\ding{174}~\textit{Puzzle Solve Rate (PSR)}, the fraction of puzzles solved within each capability category;
\ding{175}~\textit{Hint Trigger Rate (HTR)}, the fraction of episodes that trigger an automatic progress hint; and
\ding{176}~\textit{Hinted Puzzle Solve Rate (HPSR)}, the fraction of hinted puzzles subsequently solved.

\noindent\textbf{Interaction Metrics.} We measure physical execution reliability through three metrics:
\ding{172}~\textit{Interaction Success Rate (ISR)}, the per-episode fraction of object interactions executed successfully by the environment;
\ding{173}~\textit{Take Success Rate (TSR)}, the success rate across all \texttt{take} attempts; and
\ding{174}~\textit{Use Success Rate (USR)}, the success rate across attempts to apply a held item to a target object.

\noindent\textbf{Intent and Feedback Metrics.} To separate purposeful planning from trial-and-error execution—and to test whether agents visually perceive failed actions—we report four metrics:
\ding{172}~\textit{Take Intent--Outcome Consistency (TIOC)}~\citep{mm_escape}, the fraction of successful \texttt{take} actions that retrieved the agent's stated target;
\ding{173}~\textit{Use Intent--Outcome Consistency (UIOC)}, the fraction of successful \texttt{use} actions that applied the intended item to the intended target; and, under visual-only evaluation without textual failure messages,
\ding{174}~\textit{Failure Awareness Rate (FAR)}, the fraction of failed actions whose lack of effect the model recognizes solely from visual observations, alongside
\ding{175}~\textit{Action Adjustment Rate (AAR)}, the fraction of recognized failures followed by an adaptive change in the next action.

\noindent\textbf{Cost Metrics.} We track embodied exploration and compute efficiency using four metrics:
\ding{172}~\textit{Average Steps (AS)}, the mean total environment actions per episode;
\ding{173}~\textit{Average Movement Steps (AMS)}, the mean movement actions spent per solved puzzle;
\ding{174}~\textit{Average Interaction Steps (AIS)}, the mean object-interaction actions per solved puzzle; and
\ding{175}~\textit{Token Consumption (TC)}, the mean combined input and output token usage per episode.

\section{CoordMem}
\label{sec:method}

\begin{figure*}[!t]
    \centering
    \includegraphics[width=\textwidth]{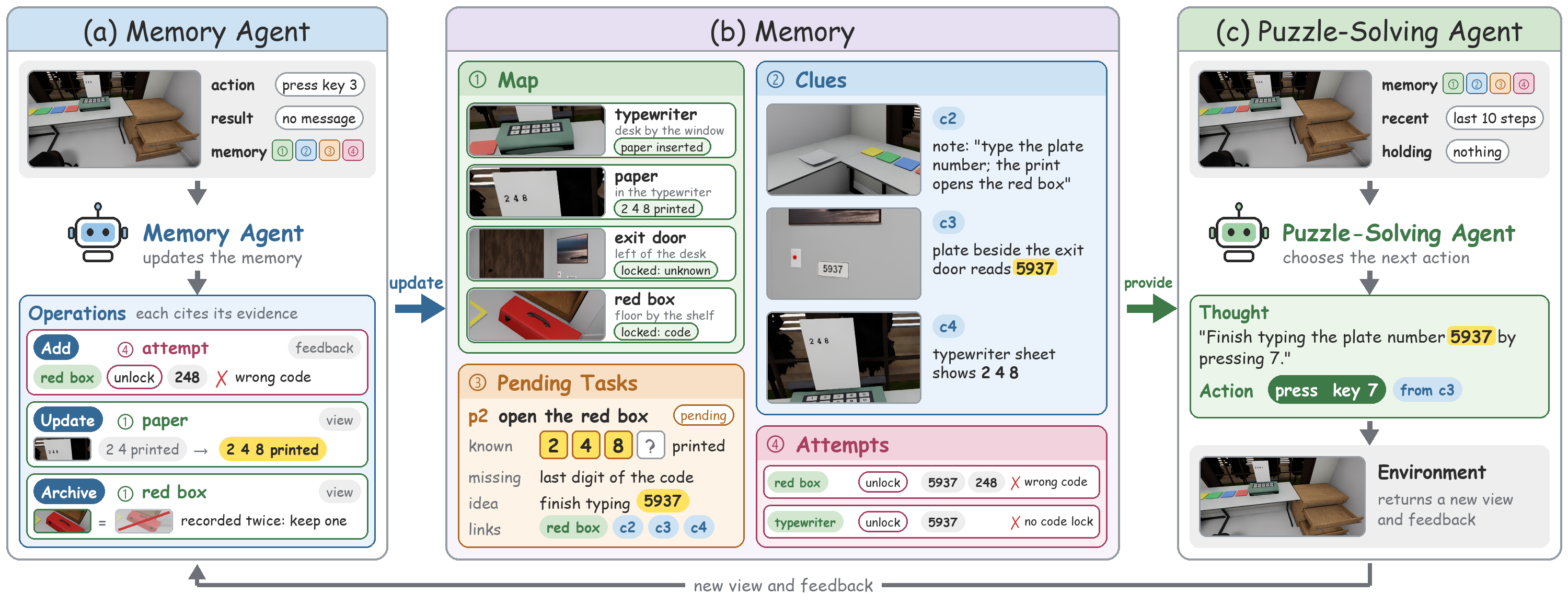}
    \caption{Overview of CoordMem with an illustrative example. (a) The memory agent converts each new view and feedback into evidence-backed add, update, or archive operations. (b) Structured memory tracks Map, Clues, Pending Tasks, and Attempts. (c) The solver uses selected memory and the current view to act.}
    \label{fig:coordmem}
\end{figure*}

Long-horizon escape rooms place severe demands on working memory: an agent must preserve early clues whose relevance only becomes clear rooms later, track mutable object states as drawers and doors open, and avoid cycling through already-failed actions. Standard sliding-window histories either evict distant discoveries or overwhelm action selection with stale visual frames. Echoing recent insights from typed stateful memory~\citep{zhang2026_worldlines} and targeted context repair~\citep{huang2026_ffr}, we introduce \textbf{CoordMem}, a decoupled memory architecture that separates \emph{evidence-grounded memory curation} from \emph{step-by-step action selection} (\PMEFloatLink{fig:coordmem}{Figure~\ref*{fig:coordmem}}).

Before every decision, a dedicated \emph{memory agent} receives the current memory store, the latest first-person RGB frame, and the previous action with its environment feedback. Rather than appending raw logs, it emits structured \texttt{add}, \texttt{update}, or \texttt{archive} operations—each anchored to supporting visual observations or feedback receipts—and selectively surfaces the subset of entries relevant to the current situation. A separate \emph{puzzle-solving agent} then chooses the next action conditioned solely on the current view and this curated working context. CoordMem organizes persistent episode knowledge into four structured stores:

\noindent\textbf{Map.} To support reliable re-localization and state tracking across rooms, the memory agent maintains one canonical entry per object. Entries disambiguate instances using room identity and nearby spatial landmarks, update mutable locations and states in place, nest sub-component states (such as drawers or latches) under their parent object, and flag parts that remain uninspected.

\noindent\textbf{Clues.} To prevent premature forgetting of seemingly disconnected observations, the memory agent stores potentially puzzle-relevant evidence even before its downstream role is understood. Each clue entry pairs a visual source image with a concise textual transcript preserving exact digits, text, or symbols, automatically replacing the image whenever a closer or sharper view is captured.

\noindent\textbf{Pending Tasks.} To maintain global coherence across dependent subgoals, the memory agent tracks unresolved objectives while explicitly separating confirmed facts from missing prerequisites. Each pending task links to its relevant \textit{Map} objects and \textit{Clues} entries and may record active working hypotheses for resolving the bottleneck.

\noindent\textbf{Attempts.} To eliminate repetitive trial-and-error loops, the memory agent logs every unsuccessful interaction together with its target object and the item or code tried. Targets are resolved against canonical entries in \textit{Map} so attempts can be grouped by object and sub-part while keeping distinct inputs—and currently unmatched attempts—cleanly separated.

\section{Experiments}
\label{sec:experiments}

\begin{table*}[t]
\centering
\captionsetup{position=top}
\caption{PuzzleMixEscape results by difficulty group. For ER and CC, bold and underlining indicate the highest and second-highest distinct scores in each group, respectively.}
\label{tab:main_results}
\definecolor{GroupA}{HTML}{E8F2E8}
\definecolor{GroupB}{HTML}{E9F1F8}
\definecolor{GroupC}{HTML}{FCF0E3}
\definecolor{GroupD}{HTML}{F0EBF7}

\begingroup
\fontsize{7.6}{10.2}\selectfont
\setlength{\tabcolsep}{0pt}
\setlength{\fboxsep}{0pt}
\def\MRstrut{\rule[-2.5pt]{0pt}{10pt}}
\def\MRgap{\hspace{0.85pt}}
\newlength{\MRmodelwidth}
\newlength{\MRnameprobe}
\def\MRmeasure#1{\settowidth{\MRnameprobe}{#1}%
  \ifdim\MRnameprobe>\MRmodelwidth\setlength{\MRmodelwidth}{\MRnameprobe}\fi}
\forcsvlist{\MRmeasure}{GPT-6-astra,GPT-6.1-sol,GPT-6.1-terra,Claude-Opus-5.5,Qwen-3.8-Max,Gemini-3.8-Flash}
\addtolength{\MRmodelwidth}{5pt}
\def\MRmodel#1{\makebox[\MRmodelwidth][l]{\MRstrut#1}\MRgap}
\def\MRband#1#2{\makebox[109.25pt][c]{\MRstrut\textbf{#2}}\MRgap}
\def\MRup{\kern.30pt\raisebox{.25pt}{\ensuremath{\uparrow}}}
\def\MRdown{\kern.30pt\raisebox{.25pt}{\ensuremath{\downarrow}}}
\def\MRhead#1#2{\makebox[17.5pt][c]{\MRstrut{\fontsize{6.2}{8}\selectfont\textbf{#2}}}\MRgap}
\def\MRbodystrut{\rule[-3.5pt]{0pt}{11.2pt}}
\def\MRvalue#1#2{\makebox[17.5pt][c]{\MRbodystrut{\fontsize{6.2}{8}\selectfont#2}}\MRgap}
\def\MRpanel#1{\colorbox{#1}{\rule[-59.5pt]{0pt}{67.2pt}\hspace{109.25pt}}\MRgap}
\def\MRrule#1#2{\rlap{\smash{\kern-0.58pt{\color{black!70}\vrule width .32pt height #1 depth #2}}}}
\def\MRrowdivider{\MRrule{7.5pt}{3.1pt}}
\def\MRpaneldivider{\MRrule{7.7pt}{59.5pt}}
\def\MRpanels{\rlap{\smash{\hspace{\dimexpr\MRmodelwidth+.85pt\relax}\MRpaneldivider\MRpanel{GroupA}\MRpaneldivider\MRpanel{GroupB}\MRpaneldivider\MRpanel{GroupC}\MRpaneldivider\MRpanel{GroupD}}}}
\def\MRhuman#1{\makebox[17.5pt][c]{\MRstrut{\fontsize{6.2}{8}\selectfont#1}}\MRgap}
\noindent\resizebox{\linewidth}{!}{\begin{tabular}{@{}*{25}{c@{}}}
\toprule
\MRmodel{}\MRrowdivider & \multicolumn{6}{@{}c@{}}{\MRband{GroupA}{Easy}\MRrowdivider} & \multicolumn{6}{@{}c@{}}{\MRband{GroupB}{Medium-A}\MRrowdivider} & \multicolumn{6}{@{}c@{}}{\MRband{GroupC}{Medium-B}\MRrowdivider} & \multicolumn{6}{@{}c@{}}{\MRband{GroupD}{Hard}} \\
\cmidrule(lr){2-7}\cmidrule(lr){8-13}\cmidrule(lr){14-19}\cmidrule(lr){20-25}
\MRmodel{\textbf{Models}}\MRrowdivider & \MRhead{GroupA}{ER\MRup} & \MRhead{GroupA}{CC\MRup} & \MRhead{GroupA}{ISR\MRup} & \MRhead{GroupA}{AS\MRdown} & \MRhead{GroupA}{TC\MRdown} & \MRhead{GroupA}{HTR\MRdown}\MRrowdivider & \MRhead{GroupB}{ER\MRup} & \MRhead{GroupB}{CC\MRup} & \MRhead{GroupB}{ISR\MRup} & \MRhead{GroupB}{AS\MRdown} & \MRhead{GroupB}{TC\MRdown} & \MRhead{GroupB}{HTR\MRdown}\MRrowdivider & \MRhead{GroupC}{ER\MRup} & \MRhead{GroupC}{CC\MRup} & \MRhead{GroupC}{ISR\MRup} & \MRhead{GroupC}{AS\MRdown} & \MRhead{GroupC}{TC\MRdown} & \MRhead{GroupC}{HTR\MRdown}\MRrowdivider & \MRhead{GroupD}{ER\MRup} & \MRhead{GroupD}{CC\MRup} & \MRhead{GroupD}{ISR\MRup} & \MRhead{GroupD}{AS\MRdown} & \MRhead{GroupD}{TC\MRdown} & \MRhead{GroupD}{HTR\MRdown} \\
\midrule
\MRmodel{Human}\MRrowdivider & \MRhuman{100.0} & \MRhuman{100.0} & \MRhuman{89.8} & \MRhuman{29.1} & \MRhuman{---} & \MRhuman{0.0}\MRrowdivider & \MRhuman{100.0} & \MRhuman{100.0} & \MRhuman{69.6} & \MRhuman{81.0} & \MRhuman{---} & \MRhuman{0.0}\MRrowdivider & \MRhuman{100.0} & \MRhuman{100.0} & \MRhuman{78.3} & \MRhuman{59.4} & \MRhuman{---} & \MRhuman{0.0}\MRrowdivider & \MRhuman{100.0} & \MRhuman{100.0} & \MRhuman{74.9} & \MRhuman{109.5} & \MRhuman{---} & \MRhuman{0.0} \\
\midrule
\MRpanels\MRmodel{GPT-6-astra} & \MRvalue{GroupA}{\textbf{97.4}} & \MRvalue{GroupA}{\textbf{98.7}} & \MRvalue{GroupA}{68.2} & \MRvalue{GroupA}{69.0} & \MRvalue{GroupA}{283.3} & \MRvalue{GroupA}{30.0} & \MRvalue{GroupB}{\textbf{81.8}} & \MRvalue{GroupB}{\textbf{94.3}} & \MRvalue{GroupB}{37.6} & \MRvalue{GroupB}{146.0} & \MRvalue{GroupB}{645.3} & \MRvalue{GroupB}{40.0} & \MRvalue{GroupC}{\underline{68.2}} & \MRvalue{GroupC}{\underline{85.7}} & \MRvalue{GroupC}{31.2} & \MRvalue{GroupC}{133.2} & \MRvalue{GroupC}{659.1} & \MRvalue{GroupC}{60.0} & \MRvalue{GroupD}{\textbf{9.1}} & \MRvalue{GroupD}{\textbf{47.1}} & \MRvalue{GroupD}{24.9} & \MRvalue{GroupD}{233.5} & \MRvalue{GroupD}{1223.5} & \MRvalue{GroupD}{90.0} \\
\MRmodel{GPT-6.1-sol} & \MRvalue{GroupA}{\underline{79.5}} & \MRvalue{GroupA}{\underline{92.0}} & \MRvalue{GroupA}{68.1} & \MRvalue{GroupA}{70.4} & \MRvalue{GroupA}{303.3} & \MRvalue{GroupA}{40.0} & \MRvalue{GroupB}{\textbf{81.8}} & \MRvalue{GroupB}{\underline{88.6}} & \MRvalue{GroupB}{48.1} & \MRvalue{GroupB}{125.6} & \MRvalue{GroupB}{584.2} & \MRvalue{GroupB}{40.0} & \MRvalue{GroupC}{\textbf{81.8}} & \MRvalue{GroupC}{\textbf{88.9}} & \MRvalue{GroupC}{30.5} & \MRvalue{GroupC}{131.8} & \MRvalue{GroupC}{671.2} & \MRvalue{GroupC}{70.0} & \MRvalue{GroupD}{\textbf{9.1}} & \MRvalue{GroupD}{\underline{45.1}} & \MRvalue{GroupD}{23.5} & \MRvalue{GroupD}{235.0} & \MRvalue{GroupD}{1233.7} & \MRvalue{GroupD}{90.0} \\
\MRmodel{GPT-6.1-terra} & \MRvalue{GroupA}{69.2} & \MRvalue{GroupA}{86.7} & \MRvalue{GroupA}{63.7} & \MRvalue{GroupA}{89.3} & \MRvalue{GroupA}{375.0} & \MRvalue{GroupA}{60.0} & \MRvalue{GroupB}{\underline{63.6}} & \MRvalue{GroupB}{77.9} & \MRvalue{GroupB}{40.1} & \MRvalue{GroupB}{157.4} & \MRvalue{GroupB}{738.0} & \MRvalue{GroupB}{60.0} & \MRvalue{GroupC}{50.0} & \MRvalue{GroupC}{66.4} & \MRvalue{GroupC}{23.9} & \MRvalue{GroupC}{155.7} & \MRvalue{GroupC}{778.5} & \MRvalue{GroupC}{70.0} & \MRvalue{GroupD}{\underline{0.0}} & \MRvalue{GroupD}{32.0} & \MRvalue{GroupD}{18.4} & \MRvalue{GroupD}{250.0} & \MRvalue{GroupD}{1295.1} & \MRvalue{GroupD}{100.0} \\
\MRmodel{Claude-Opus-5.5} & \MRvalue{GroupA}{\underline{79.5}} & \MRvalue{GroupA}{\underline{92.0}} & \MRvalue{GroupA}{62.1} & \MRvalue{GroupA}{91.9} & \MRvalue{GroupA}{485.9} & \MRvalue{GroupA}{40.0} & \MRvalue{GroupB}{36.4} & \MRvalue{GroupB}{69.2} & \MRvalue{GroupB}{38.9} & \MRvalue{GroupB}{173.0} & \MRvalue{GroupB}{978.5} & \MRvalue{GroupB}{80.0} & \MRvalue{GroupC}{50.0} & \MRvalue{GroupC}{75.8} & \MRvalue{GroupC}{30.9} & \MRvalue{GroupC}{169.1} & \MRvalue{GroupC}{1037.8} & \MRvalue{GroupC}{100.0} & \MRvalue{GroupD}{\textbf{9.1}} & \MRvalue{GroupD}{44.3} & \MRvalue{GroupD}{29.2} & \MRvalue{GroupD}{250.0} & \MRvalue{GroupD}{1687.0} & \MRvalue{GroupD}{100.0} \\
\MRmodel{Qwen-3.8-Max} & \MRvalue{GroupA}{41.0} & \MRvalue{GroupA}{62.1} & \MRvalue{GroupA}{50.3} & \MRvalue{GroupA}{121.0} & \MRvalue{GroupA}{623.1} & \MRvalue{GroupA}{70.0} & \MRvalue{GroupB}{36.4} & \MRvalue{GroupB}{56.8} & \MRvalue{GroupB}{32.4} & \MRvalue{GroupB}{171.0} & \MRvalue{GroupB}{873.0} & \MRvalue{GroupB}{80.0} & \MRvalue{GroupC}{9.1} & \MRvalue{GroupC}{33.3} & \MRvalue{GroupC}{24.9} & \MRvalue{GroupC}{198.9} & \MRvalue{GroupC}{1189.9} & \MRvalue{GroupC}{100.0} & \MRvalue{GroupD}{\underline{0.0}} & \MRvalue{GroupD}{12.1} & \MRvalue{GroupD}{24.1} & \MRvalue{GroupD}{250.0} & \MRvalue{GroupD}{1590.3} & \MRvalue{GroupD}{100.0} \\
\MRmodel{Gemini-3.8-Flash} & \MRvalue{GroupA}{51.3} & \MRvalue{GroupA}{69.0} & \MRvalue{GroupA}{37.4} & \MRvalue{GroupA}{124.0} & \MRvalue{GroupA}{1576.3} & \MRvalue{GroupA}{90.0} & \MRvalue{GroupB}{18.2} & \MRvalue{GroupB}{55.6} & \MRvalue{GroupB}{19.7} & \MRvalue{GroupB}{193.8} & \MRvalue{GroupB}{2595.1} & \MRvalue{GroupB}{80.0} & \MRvalue{GroupC}{0.0} & \MRvalue{GroupC}{49.3} & \MRvalue{GroupC}{14.0} & \MRvalue{GroupC}{200.0} & \MRvalue{GroupC}{3329.6} & \MRvalue{GroupC}{100.0} & \MRvalue{GroupD}{\underline{0.0}} & \MRvalue{GroupD}{18.1} & \MRvalue{GroupD}{11.6} & \MRvalue{GroupD}{250.0} & \MRvalue{GroupD}{4174.0} & \MRvalue{GroupD}{100.0} \\
\bottomrule
\end{tabular}}
\endgroup
\end{table*}

\begin{table*}[t]
\centering
\captionsetup{position=top}
\caption{Puzzle-level results for six models by primary capability (HPSR: solved after a relevant hint / hinted).}
\label{tab:puzzle_performance}
\begingroup
\definecolor{GroupA}{HTML}{E8F2E8}
\definecolor{GroupB}{HTML}{E9F1F8}
\definecolor{GroupC}{HTML}{FCF0E3}
\definecolor{GroupD}{HTML}{F0EBF7}
\definecolor{GroupE}{HTML}{F5F2DD}
\definecolor{GroupF}{HTML}{F5E8EC}
\fontsize{6.8}{8.7}\selectfont
\setlength{\tabcolsep}{0pt}
\setlength{\fboxsep}{0pt}
\newcount\PCcol
\newcommand{\PCwidth}{\ifcase\PCcol 17.2pt\or 20pt\or 17.2pt\or 17.2pt\fi}
\newcommand{\PCadvance}{\global\advance\PCcol by 1\relax\ifnum\PCcol=4\relax\global\PCcol=0\relax\fi}
\newcommand{\PCcell}[2]{\makebox[\PCwidth][c]{\rule[-3.17pt]{0pt}{10.14pt}{\fontsize{6.2}{8}\selectfont#2}}\PCadvance}
\newcommand{\PCpanel}[2]{\colorbox{#1}{\rule[-53.88pt]{0pt}{60.85pt}\hspace{#2}}}
\newcommand{\PCline}[2]{{\color{black!50}\vrule width .35pt height #1 depth #2}}
\newcommand{\PCdividers}[2]{\rlap{\smash{%
 \kern55.95pt\PCline{#1}{#2}%
 \kern73pt\PCline{#1}{#2}%
 \kern73.25pt\PCline{#1}{#2}%
 \kern73.25pt\PCline{#1}{#2}%
 \kern73.25pt\PCline{#1}{#2}%
 \kern73.25pt\PCline{#1}{#2}}}}
\newcommand{\PCpanels}{\rlap{\smash{\kern56.7pt%
 \PCpanel{GroupA}{73.6pt}\PCpanel{GroupB}{73.6pt}\PCpanel{GroupC}{73.6pt}%
 \PCpanel{GroupD}{73.6pt}\PCpanel{GroupE}{73.6pt}\PCpanel{GroupF}{71.6pt}}}%
 \PCdividers{6.97pt}{53.88pt}}
\newcommand{\PCmodel}[1]{\global\PCcol=0\makebox[55.2pt][l]{#1}}
\newcommand{\PChead}[3]{\makebox[\PCwidth][c]{{\fontsize{5.5}{7}\selectfont\textbf{#2}\rlap{\(#3\)}}}\PCadvance}
\renewcommand{\arraystretch}{1.0}
\setlength{\aboverulesep}{1.5pt}\setlength{\belowrulesep}{2.4pt}
\newcommand{\PCmetrics}[1]{\PChead{#1}{HPSR}{\uparrow} & \PChead{#1}{PSR}{\uparrow} & \PChead{#1}{AMS}{\downarrow} & \PChead{#1}{AIS}{\downarrow}}
\resizebox{\linewidth}{!}{\begin{tabular}{@{}l@{\hspace{1.5pt}}*{5}{cccc@{\hspace{2pt}}}cccc@{}}
\toprule
\PCdividers{6.97pt}{3.5pt} & \multicolumn{4}{c}{\hspace*{-2pt}\textbf{Explore}} & \multicolumn{4}{c}{\hspace*{-2pt}\textbf{Spatial}} & \multicolumn{4}{c}{\hspace*{-2pt}\textbf{Physics}} & \multicolumn{4}{c}{\hspace*{-2pt}\textbf{Plan}} & \multicolumn{4}{c}{\hspace*{-2pt}\textbf{Math}} & \multicolumn{4}{c}{\textbf{Logic}} \\
\cmidrule(lr){2-5}\cmidrule(lr){6-9}\cmidrule(lr){10-13}\cmidrule(lr){14-17}\cmidrule(lr){18-21}\cmidrule(lr){22-25}
\PCdividers{6.97pt}{3.5pt}\PCmodel{\textbf{Models}} & \PCmetrics{1.687pt} & \PCmetrics{1.562pt} & \PCmetrics{1.562pt} & \PCmetrics{1.562pt} & \PCmetrics{1.562pt} & \PCmetrics{1.062pt} \\
\midrule
\PCpanels\PCmodel{GPT-6-astra} &
  \PCcell{GroupA}{4/4} & \PCcell{GroupA}{76.0\%} & \PCcell{GroupA}{14.90} & \PCcell{GroupA}{14.09} &
  \PCcell{GroupB}{9/30} & \PCcell{GroupB}{72.8\%} & \PCcell{GroupB}{18.07} & \PCcell{GroupB}{21.61} &
  \PCcell{GroupC}{11/30} & \PCcell{GroupC}{64.8\%} & \PCcell{GroupC}{22.69} & \PCcell{GroupC}{24.20} &
  \PCcell{GroupD}{13/41} & \PCcell{GroupD}{57.3\%} & \PCcell{GroupD}{54.98} & \PCcell{GroupD}{54.57} &
  \PCcell{GroupE}{0/0} & \PCcell{GroupE}{100.0\%} & \PCcell{GroupE}{15.69} & \PCcell{GroupE}{14.46} &
  \PCcell{GroupF}{9/11} & \PCcell{GroupF}{88.1\%} & \PCcell{GroupF}{24.97} & \PCcell{GroupF}{26.24} \\
\PCmodel{GPT-6.1-sol} &
  \PCcell{GroupA}{6/9} & \PCcell{GroupA}{78.7\%} & \PCcell{GroupA}{11.96} & \PCcell{GroupA}{14.02} &
  \PCcell{GroupB}{25/43} & \PCcell{GroupB}{72.8\%} & \PCcell{GroupB}{23.12} & \PCcell{GroupB}{25.41} &
  \PCcell{GroupC}{11/32} & \PCcell{GroupC}{60.2\%} & \PCcell{GroupC}{16.84} & \PCcell{GroupC}{19.70} &
  \PCcell{GroupD}{17/48} & \PCcell{GroupD}{54.6\%} & \PCcell{GroupD}{51.23} & \PCcell{GroupD}{51.95} &
  \PCcell{GroupE}{0/0} & \PCcell{GroupE}{100.0\%} & \PCcell{GroupE}{13.37} & \PCcell{GroupE}{9.26} &
  \PCcell{GroupF}{11/11} & \PCcell{GroupF}{89.8\%} & \PCcell{GroupF}{19.20} & \PCcell{GroupF}{30.27} \\
\PCmodel{GPT-6.1-terra} &
  \PCcell{GroupA}{12/17} & \PCcell{GroupA}{61.1\%} & \PCcell{GroupA}{19.29} & \PCcell{GroupA}{17.76} &
  \PCcell{GroupB}{17/48} & \PCcell{GroupB}{53.9\%} & \PCcell{GroupB}{27.30} & \PCcell{GroupB}{24.37} &
  \PCcell{GroupC}{10/39} & \PCcell{GroupC}{44.8\%} & \PCcell{GroupC}{22.16} & \PCcell{GroupC}{24.69} &
  \PCcell{GroupD}{7/56} & \PCcell{GroupD}{26.3\%} & \PCcell{GroupD}{66.75} & \PCcell{GroupD}{50.25} &
  \PCcell{GroupE}{8/11} & \PCcell{GroupE}{83.5\%} & \PCcell{GroupE}{33.73} & \PCcell{GroupE}{25.07} &
  \PCcell{GroupF}{3/8} & \PCcell{GroupF}{66.0\%} & \PCcell{GroupF}{27.05} & \PCcell{GroupF}{24.50} \\
\PCmodel{Claude-Opus-5.5} &
  \PCcell{GroupA}{8/21} & \PCcell{GroupA}{63.8\%} & \PCcell{GroupA}{14.55} & \PCcell{GroupA}{11.00} &
  \PCcell{GroupB}{12/37} & \PCcell{GroupB}{64.2\%} & \PCcell{GroupB}{27.38} & \PCcell{GroupB}{25.28} &
  \PCcell{GroupC}{11/31} & \PCcell{GroupC}{60.9\%} & \PCcell{GroupC}{19.97} & \PCcell{GroupC}{22.32} &
  \PCcell{GroupD}{13/55} & \PCcell{GroupD}{38.2\%} & \PCcell{GroupD}{61.80} & \PCcell{GroupD}{58.41} &
  \PCcell{GroupE}{7/7} & \PCcell{GroupE}{100.0\%} & \PCcell{GroupE}{28.16} & \PCcell{GroupE}{22.48} &
  \PCcell{GroupF}{9/17} & \PCcell{GroupF}{66.0\%} & \PCcell{GroupF}{23.79} & \PCcell{GroupF}{26.35} \\
\PCmodel{Qwen-3.8-Max} &
  \PCcell{GroupA}{14/26} & \PCcell{GroupA}{30.7\%} & \PCcell{GroupA}{26.65} & \PCcell{GroupA}{29.72} &
  \PCcell{GroupB}{5/61} & \PCcell{GroupB}{21.3\%} & \PCcell{GroupB}{23.39} & \PCcell{GroupB}{22.94} &
  \PCcell{GroupC}{6/44} & \PCcell{GroupC}{29.1\%} & \PCcell{GroupC}{27.13} & \PCcell{GroupC}{35.25} &
  \PCcell{GroupD}{4/65} & \PCcell{GroupD}{9.9\%} & \PCcell{GroupD}{74.67} & \PCcell{GroupD}{72.00} &
  \PCcell{GroupE}{4/11} & \PCcell{GroupE}{36.7\%} & \PCcell{GroupE}{46.50} & \PCcell{GroupE}{34.93} &
  \PCcell{GroupF}{0/19} & \PCcell{GroupF}{13.2\%} & \PCcell{GroupF}{33.00} & \PCcell{GroupF}{65.00} \\
\PCmodel{Gemini-3.8-Flash} &
  \PCcell{GroupA}{15/25} & \PCcell{GroupA}{42.6\%} & \PCcell{GroupA}{24.27} & \PCcell{GroupA}{27.08} &
  \PCcell{GroupB}{21/65} & \PCcell{GroupB}{35.3\%} & \PCcell{GroupB}{42.46} & \PCcell{GroupB}{32.88} &
  \PCcell{GroupC}{18/49} & \PCcell{GroupC}{41.3\%} & \PCcell{GroupC}{38.49} & \PCcell{GroupC}{40.84} &
  \PCcell{GroupD}{2/65} & \PCcell{GroupD}{3.3\%} & \PCcell{GroupD}{105.00} & \PCcell{GroupD}{63.00} &
  \PCcell{GroupE}{0/5} & \PCcell{GroupE}{66.8\%} & \PCcell{GroupE}{43.46} & \PCcell{GroupE}{25.19} &
  \PCcell{GroupF}{9/22} & \PCcell{GroupF}{35.3\%} & \PCcell{GroupF}{18.20} & \PCcell{GroupF}{45.10} \\
\bottomrule
\end{tabular}}
\endgroup
\end{table*}

\subsection{Experimental Setting}
\label{sec:experimental_setting}
\begingroup
\clubpenalty=10000

\noindent\textbf{Environment and Interaction Protocol.} All models are evaluated in PuzzleMixEscape under a unified first-person interface. At every step, the agent receives its current RGB view, current inventory, self-maintained notes, and a rolling window of the 10 most recent interaction steps (observations and feedback); earlier records remain accessible through an explicit recall tool that does not consume an environment action. To reflect increasing task scale, the four difficulty tiers (\textit{Easy}, \textit{Medium-A}, \textit{Medium-B}, and \textit{Hard}) allocate action budgets of 150, 200, 200, and 250 steps, respectively. Each episode allows at most one automatic progress hint, triggered after 25, 50, 40, or 60 consecutive actions without checkpoint progress in the corresponding tier. An episode terminates upon successful escape or budget exhaustion.

\noindent\textbf{Models.} We benchmark six frontier multimodal large language models: Qwen-3.8-Max, GPT-6-astra, GPT-6.1-sol, GPT-6.1-terra, Claude-Opus-5.5, and Gemini-3.8-Flash. To ensure fair comparison across families, we configure all models with medium reasoning effort and deterministic decoding at temperature $T=0$.\par

\par
\endgroup

\subsection{Main Results}
\label{sec:main_results}

\noindent\textbf{Frontier MLLMs trail human players sharply—and collapse when exploration and puzzle complexity compound.} \PMEFloatLink{tab:main_results}{Table~\ref*{tab:main_results}} compares all six models against human performance across difficulty tiers. While human players escape 100.0\% of levels across every tier without requiring a single hint, model performance degrades steeply as difficulty scales. The strongest overall model, GPT-6-astra, nearly matches humans on Easy levels (97.4\% ER) and GPT-6.1-sol solves 81.8\% of Medium-B levels where complex puzzles appear in compact spaces. Yet on Hard levels—where complex puzzles must be solved alongside extensive multi-room exploration—escape rates collapse across the board, topping out at just 9.1\% for GPT-6-astra, GPT-6.1-sol, and Claude-Opus-5.5, and dropping to 0.0\% for the remaining models. Crucially, even on failed Hard episodes, leading models still achieve 44.3--47.1\% Checkpoint Coverage: their core failure is not getting started, but sustaining coherent execution across an entire interdependent chain.

\noindent\textbf{Hints supply missing facts, but cannot substitute for spatial or physical competence.} Dissecting puzzle-level performance by primary capability (\PMEFloatLink{tab:puzzle_performance}{Table~\ref*{tab:puzzle_performance}}) reveals sharp asymmetries in both baseline competence and hint responsiveness. GPT-6-astra and GPT-6.1-sol achieve 100.0\% solve rates on Math puzzles without needing a single hint, and recover 77\% of hinted Exploration puzzles and 91\% of hinted Logic puzzles—domains where a hint supplies a concrete missing fact or clue pointer. By contrast, the remaining four models recover 55\% of hinted Exploration puzzles but only 32\% in Logic, underscoring that revealing relevant evidence cannot compensate for weaker deductive reasoning. Most tellingly, even the top two models derive far smaller benefits from hints on Spatial Reasoning and Physical Interaction: being told \emph{what} to do does not resolve the embodied challenge of estimating 3D positions, orientations, and physical preconditions.

\noindent\textbf{Multi-stage planning is the universal bottleneck—and hints rarely rescue a broken chain.} Across nearly every evaluated model, Long-Horizon Planning yields the lowest puzzle solve rates: GPT-6-astra and GPT-6.1-sol reach only 57.3\% and 54.6\%, while all other models remain at or below 38.2\%, with Hinted Puzzle Solve Rates staying stubbornly low. Because stages in a multi-step escape plan are causally coupled, an overlooked clue or misexecuted subgoal early in the episode invalidates downstream actions, and a localized hint cannot reconstruct the broader dependency chain.

\subsection{Ablation Study on CoordMem}
\label{sec:ablation_study}

\noindent\textbf{Selective context provision outperforms dumping full episodic memory.} \PMEFloatLink{tab:memory_ablation}{Table~\ref*{tab:memory_ablation}} evaluates how CoordMem should expose its curated memory to the puzzle-solving agent. Providing \emph{selective} step-relevant memory consistently lifts performance across all task metrics, raising Escape Rate by +4.2 percentage points (52.9\% $\to$ 57.1\%), Checkpoint Coverage by +6.8 points (71.4\% $\to$ 78.2\%), and Puzzle Solve Rate by +6.4 points (66.8\% $\to$ 73.2\%) over models without CoordMem. Passing the \emph{full} memory store, by contrast, leaves Escape Rate completely flat at 52.9\% and produces only marginal gains in Checkpoint Coverage (+1.4) and Puzzle Solve Rate (+1.8).

\noindent\begin{minipage}[t]{.474\linewidth}\vspace{0pt}
\noindent Why does selectivity matter so decisively? As an escape unfolds, the agent accumulates dozens of object states, partial clues, and past interaction logs whose relevance shifts dynamically. An object noticed early may become actionable only after a matching clue is unlocked rooms later, whereas details from already-solved puzzles turn into distracting noise. Filtering memory for the decision at hand sharpens the signal-to-noise ratio, making cross-stage connections immediately salient without bloating the solver's working context.\par
\end{minipage}\hfill%
\begin{minipage}[t]{.495\linewidth}\vspace{0pt}
\centering
\captionsetup{type=table,position=top,justification=raggedright,singlelinecheck=false,skip=4pt}
\caption{Ablation of how CoordMem provides memory to the puzzle-solving agent, with results averaged across models. Full: all memory maintained by the memory agent is provided. Selective: the memory agent decides which memory to provide. Per-model ablation results are provided in Appendix~\ref{app:ablation-study}.}
\label{tab:memory_ablation}
\begingroup
\fontsize{8.5}{10.5}\selectfont
\setlength{\tabcolsep}{1.4pt}
\renewcommand{\arraystretch}{1.12}
\begin{tabular*}{\linewidth}{@{\extracolsep{\fill}}lcccc@{}}
\toprule
\textbf{Memory provision} & \textbf{ER$\uparrow$} & \textbf{CC$\uparrow$} & \textbf{PSR$\uparrow$} & \textbf{AS$\downarrow$} \\
\midrule
Models without CoordMem & 52.9 & 71.4 & 66.8 & 154.6 \\
\quad + CoordMem, Full      & 52.9 & 72.8 & 68.6 & \textbf{153.1} \\
\quad + CoordMem, Selective & \textbf{57.1} & \textbf{78.2} & \textbf{73.2} & 157.0 \\
\bottomrule
\end{tabular*}
\endgroup

\end{minipage}\par

\subsection{Diagnostic Analysis}
\label{sec:further_analysis}

\begin{figure*}[t]
    \centering
    \captionsetup[subfigure]{font=scriptsize,justification=centering}
    \noindent\makebox[\textwidth][c]{%
    \begin{minipage}[t]{124bp}
        \hrule height 0pt width 0pt\relax
        \centering
        \begin{subfigure}[t]{\linewidth}
            \centering
            \includegraphics[height=110bp]{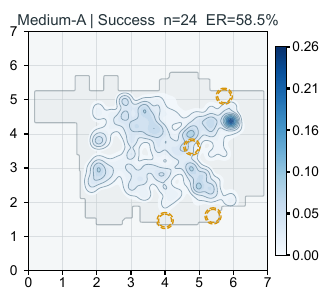}
            \captionsetup{margin={0bp,14.14bp}}
            \caption{Path density in successful runs.}
            \label{fig:further_analysis_medium_a_success}
        \end{subfigure}\par\nointerlineskip
        \begin{subfigure}[t]{\linewidth}
            \centering
            \includegraphics[height=110bp]{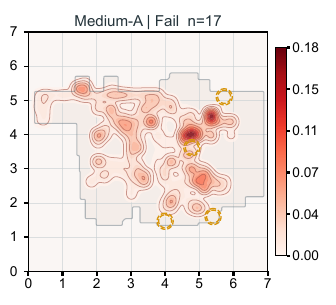}
            \captionsetup{margin={0bp,14.14bp}}
            \caption{Path density in failed runs.}
            \label{fig:further_analysis_medium_a_failure}
        \end{subfigure}
    \end{minipage}\hspace{5bp}%
    \begin{minipage}[t]{142bp}
        \hrule height 0pt width 0pt\relax
        \centering
        \begin{subfigure}[t]{\linewidth}
            \centering
            \makebox[\linewidth][c]{\kern4.43bp\includegraphics[height=110bp,trim=7bp 0 11.5bp 0,clip]{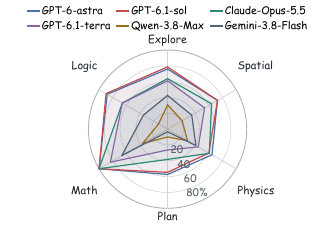}}
            \captionsetup{margin={9.20bp,0bp}}
            \caption{Puzzle solve rates by model and capability.}
            \label{fig:further_analysis_capabilities_radar}
        \end{subfigure}\par\nointerlineskip
        \begin{subfigure}[t]{\linewidth}
            \centering
            \makebox[\linewidth][c]{\kern-9.20bp\includegraphics[height=110bp,trim=7bp 0 11.5bp 0,clip]{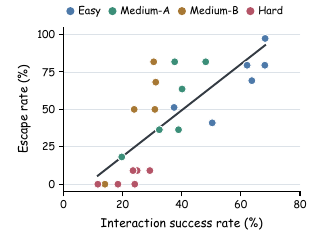}}
            \captionsetup{margin={9.20bp,0bp}}
            \caption{Escape rate vs. interaction success rate.}
            \label{fig:further_analysis_capabilities_fit}
        \end{subfigure}
    \end{minipage}\hspace{5bp}%
    \begin{minipage}[t]{174bp}
        \hrule height 0pt width 0pt\relax
        \centering
        \begin{subfigure}[t]{\linewidth}
            \centering
            \noindent\vbox to 110bp{%
                \vfil
                \hbox to \linewidth{\hfil\kern2bp%
            \begingroup
            \fontsize{7.0pt}{8.6pt}\selectfont
            \setlength{\tabcolsep}{2.5pt}
            \renewcommand{\arraystretch}{1.48}
            \setlength{\arrayrulewidth}{0.28pt}
            \begin{tabular*}{\dimexpr.96\linewidth+2bp\relax}{@{\extracolsep{\fill}}l|rr@{\hspace{6pt}}rr@{\hspace{2bp}}}
            \toprule[0.55pt]
            \textbf{Models} & \textbf{TSR} & \textbf{TIOC} & \textbf{USR} & \textbf{UIOC} \\
            \midrule[0.28pt]
            GPT-6.1-sol & 50.3 & 97.9 & 34.2 & 97.2 \\
            GPT-6-astra & 45.9 & 97.1 & 36.3 & 100.0 \\
            Claude-Opus-5.5 & 44.4 & 98.3 & 34.5 & 94.5 \\
            GPT-6.1-terra & 37.6 & 96.0 & 39.2 & 98.3 \\
            Gemini-3.8-Flash & 15.8 & 96.1 & 27.8 & 91.4 \\
            Qwen-3.8-Max & 24.7 & 85.1 & 22.0 & 86.3 \\
            \bottomrule[0.55pt]
            \end{tabular*}
            \endgroup
                \hfil}%
                \kern2bp
            }%
            \caption{Success and intent consistency in take and use.}
            \label{fig:further_analysis_intent_outcome}
        \end{subfigure}\par\nointerlineskip
        \begin{subfigure}[t]{\linewidth}
            \centering
            \noindent\vbox to 110bp{%
                \vfil
                \hbox to \linewidth{\hss%
                    \includegraphics[trim=0 11bp 0 10.4bp,clip,width=171bp]{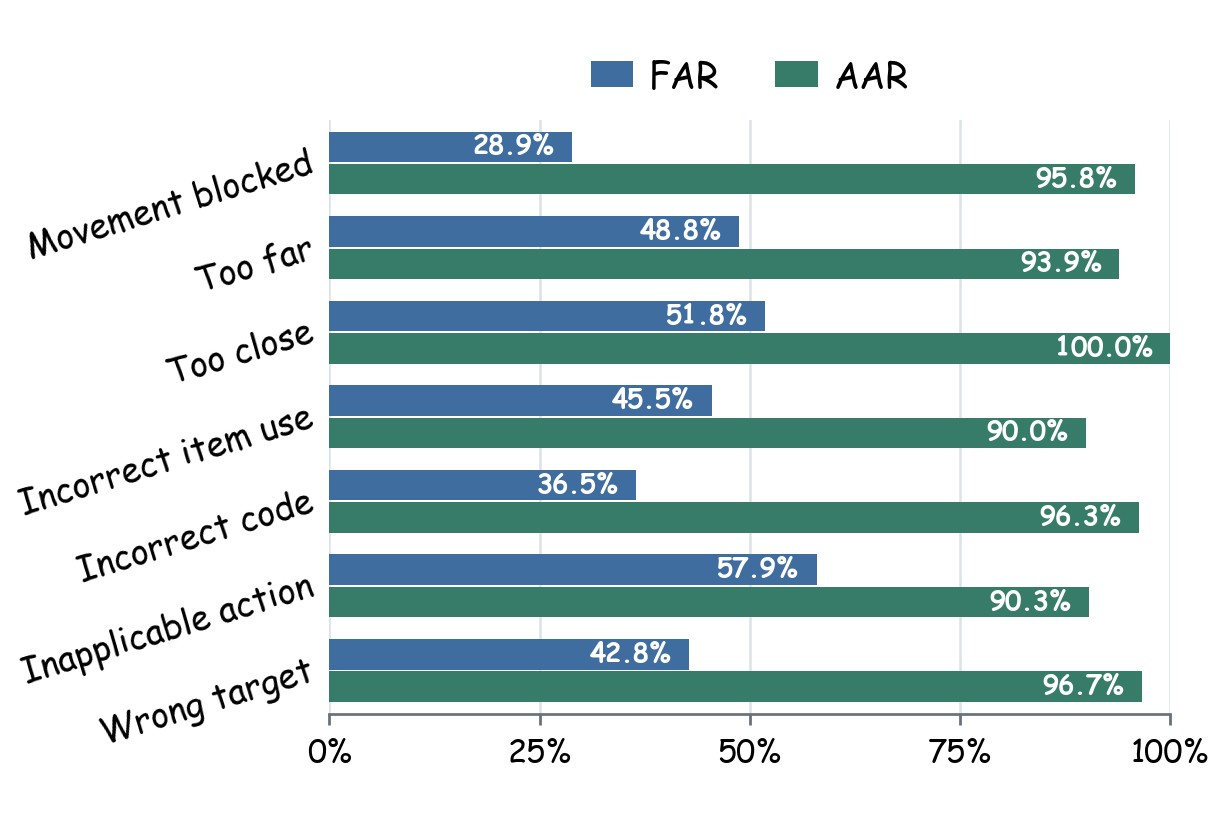}%
                \hss}%
            }%
            \captionsetup{width=\linewidth}
            \caption{FAR and AAR by failure type.}
            \label{fig:further_analysis_failure_feedback}
        \end{subfigure}
    \end{minipage}%
    }
    \captionsetup{singlelinecheck=false,justification=raggedright}
    \caption{\textbf{Diagnostic analysis of model behavior in PuzzleMixEscape.} (a--b) Spatial path-density maps for successful and failed Medium-A runs; dashed yellow contours mark key clue zones. (c) Puzzle solve rates across six capability dimensions. (d) Interaction success rate versus escape rate across model--difficulty pairs, with linear fit. (e) Execution success rates and intent--outcome consistency for \texttt{take} and \texttt{use}. (f) Visual failure awareness (FAR) and action adjustment (AAR) without textual failure feedback.}\label{fig:further_analysis_panels}
\end{figure*}

To move beyond aggregate scores and uncover the exact failure mechanisms behind the Hard-tier collapse, we pose five targeted diagnostic questions (\PMEFloatLink{fig:further_analysis_panels}{Figure~\ref*{fig:further_analysis_panels}} and \PMEFloatLink{tab:control_abc}{Table~\ref*{tab:control_abc}}).

\noindent\textbf{1. Do failed trajectories miss clues, or stall after finding them?} Comparing spatial visitation heatmaps on Medium-A (\PMEFloatLink{fig:further_analysis_medium_a_success}{Figure~\ref*{fig:further_analysis_panels}\subref*{fig:further_analysis_medium_a_success}} vs.\ \PMEFloatLink{fig:further_analysis_medium_a_failure}{\subref*{fig:further_analysis_medium_a_failure}}) reveals a counterintuitive pattern: failed runs still reach the neighborhoods of key clues. The divergence occurs \emph{after} arrival—failed runs linger roughly twice as long within 1~m of key clues, averaging 29.3 steps and approximately 17 interactions compared with 14.5 steps and about 8 interactions in successful escapes. Models thus fail less because they miss clues than because they struggle to turn discovered evidence into decisive follow-up steps.

\begingroup
\noindent\textbf{2. Do stronger escapers excel at one skill, or stay balanced across all six?} \PMEFloatLink{fig:further_analysis_capabilities_radar}{Figure~\ref*{fig:further_analysis_panels}\subref*{fig:further_analysis_capabilities_radar}} shows that the two highest-escaping models (GPT-6-astra and GPT-6.1-sol) lead or co-lead across \emph{every} capability axis rather than compensating for a blind spot with a single spike. \PMEFloatLink{fig:further_analysis_capabilities_fit}{Figure~\ref*{fig:further_analysis_panels}\subref*{fig:further_analysis_capabilities_fit}} further confirms a tight linear relationship between Interaction Success Rate and Escape Rate across model--difficulty pairs. High escape rates therefore require balanced cross-capability competence backed by reliable physical execution—an interdependence invisible to single-skill benchmarks.\par
\endgroup

\noindent\textbf{3. Are low interaction success rates caused by random trial and error?} Using GPT-6.1-sol as an intent--outcome judge over trajectories with clear evidence (\PMEFloatLink{fig:further_analysis_intent_outcome}{Figure~\ref*{fig:further_analysis_panels}\subref*{fig:further_analysis_intent_outcome}}), we find that all six models achieve TIOC and UIOC above 85\%—and frontier models exceed 94--100\%—even though no model surpasses 50.3\% TSR or 39.2\% USR. Models are therefore acting purposefully rather than clicking blindly; their frequent interaction failures stem from misjudging physical preconditions such as reachability, viewpoint alignment, or object state.

\noindent\textbf{4. Can models visually detect failed actions without textual error feedback?} When we withhold textual failure messages so agents must infer execution outcomes purely from post-action RGB frames, Escape Rate plunges from 60.0\% to 42.9\% for GPT-6.1-sol and from 20.0\% to 2.9\% for Qwen-3.8-Max. Across seven failure categories (\PMEFloatLink{fig:further_analysis_failure_feedback}{Figure~\ref*{fig:further_analysis_panels}\subref*{fig:further_analysis_failure_feedback}}), models visually recognize only 28.9--57.9\% of failed actions (FAR), yet adjust their next action in 90.0--100.0\% of cases once a failure is noticed (AAR). The bottleneck is thus \emph{visual failure perception}, not corrective planning.

\noindent\begin{minipage}[t]{.474\linewidth}\vspace{0pt}
\noindent\textbf{5. Can models solve in a 3D room the exact puzzles they already solve in text or images?} To test the knowing--doing chasm directly, we present identical benchmark-style Math and Logic puzzles across three controlled modalities: text, a static image, and an interactive escape room (\PMEFloatLink{tab:control_abc}{Table~\ref*{tab:control_abc}}). Average accuracy stays near ceiling on text (97.9\%) and images (95.4\%), yet plunges to 54.3\% in rooms.\par
\end{minipage}\hfill%
\begin{minipage}[t]{.495\linewidth}\vspace{0pt}
\centering
\captionsetup{type=table,position=top,justification=raggedright,singlelinecheck=false,skip=4pt}
    \caption{Mean solve rates (\%) of models on the same puzzles presented as text, as an image, and in an escape room. Per-model results are provided in Appendix~\ref{app:puzzle-format-comparison}.}
    \label{tab:control_abc}
    \begingroup
    \fontsize{8.5}{10.5}\selectfont
    \setlength{\tabcolsep}{1.4pt}
    \renewcommand{\arraystretch}{1.12}
    \begin{tabular*}{\linewidth}{@{\extracolsep{\fill}}lccc@{}}
    \toprule[0.55pt]
    \textbf{Puzzle type} & \textbf{Text} & \textbf{Image} & \textbf{Room} \\
    \midrule[0.28pt]
    Math    & 100.0 & 99.3 & 56.9 \\
    Logic   & 95.7 & 91.4 & 51.5 \\
    \midrule[0.28pt]
    Overall & 97.9 & 95.4 & 54.3 \\
    \bottomrule[0.55pt]
    \end{tabular*}
    \endgroup

\end{minipage}\par
Crucially, the overwhelming majority of room failures occur on puzzles that the exact same model solved effortlessly as text and as a static image. This controlled comparison crystallizes the central finding of PuzzleMixEscape: frontier MLLMs frequently \emph{know} how to solve the puzzle, yet fail to discover its clues, ground prerequisites, and execute the solution inside an embodied scene.

\section{Conclusion}
\label{sec:conclusion}

We introduced \textbf{PuzzleMixEscape}, an interactive 3D escape-room benchmark of 94 human-validated levels that unifies autonomous exploration, diverse puzzle mechanisms, and multi-stage physical dependencies within one coherent testbed. Evaluating six frontier MLLMs exposes a fundamental \emph{knowing--doing chasm}: models that solve standalone puzzles with near-human accuracy still collapse to at most 9.1\% escape rate when complex reasoning must be sustained across multi-room exploration, stalled by missed visual failure cues, fragile physical preconditions, and eroding long-horizon state coherence. To address the memory bottleneck, we presented \textbf{CoordMem}, showing that decoupling evidence-grounded memory curation from action selection—and selectively surfacing step-relevant context—yields meaningful gains where naive full-memory injection does not. We hope PuzzleMixEscape serves as a practical compass for embodied multimodal agents that go beyond isolated problem solving to reliably explore, reason, and act across long horizons.

\FloatBarrier
\section*{LLM Usage Statement}
We used Claude Code and Codex as LLM-based assistants during three stages of this work: (i) preliminary literature discovery and sourcing of public escape-room puzzle references, (ii) engineering support for level implementation, data-collection tooling, and evaluation-metric scripts, and (iii) manuscript editing for clarity and figure presentation. All scientific claims, experimental protocols, measurements, and analyses were verified by the authors, who take full responsibility for the content of this paper.
{
\renewcommand{\bibfont}{\normalfont\fontsize{9}{11.5}\selectfont}%
\setlength{\bibhang}{10pt}\setlength{\bibsep}{5.5pt}%

}
\clearpage

\nonfrenchspacing
\setlength{\textfloatsep}{20pt plus 2pt minus 4pt}
\setlength{\dbltextfloatsep}{20pt plus 2pt minus 4pt}
\setlength{\intextsep}{12pt plus 2pt minus 2pt}
\setlength{\floatsep}{12pt plus 2pt minus 2pt}
\setlength{\dblfloatsep}{12pt plus 2pt minus 2pt}
\setcounter{figure}{0}
\setcounter{table}{0}
\setcounter{equation}{0}
\renewcommand{\theHfigure}{app.\arabic{figure}}
\renewcommand{\theHtable}{app.\arabic{table}}
\renewcommand{\theHequation}{app.\arabic{equation}}
\raggedbottom
\renewcommand{\thefigure}{\alph{figure}}
\section*{Appendix}

\appendix
\section{Validation}
\label{app:level-validation}

We reviewed recordings of model gameplay and played the levels ourselves to check that interactions worked as intended and that the puzzles could be solved.

\begin{figure*}[t]
  \centering
  \includegraphics[width=\textwidth]{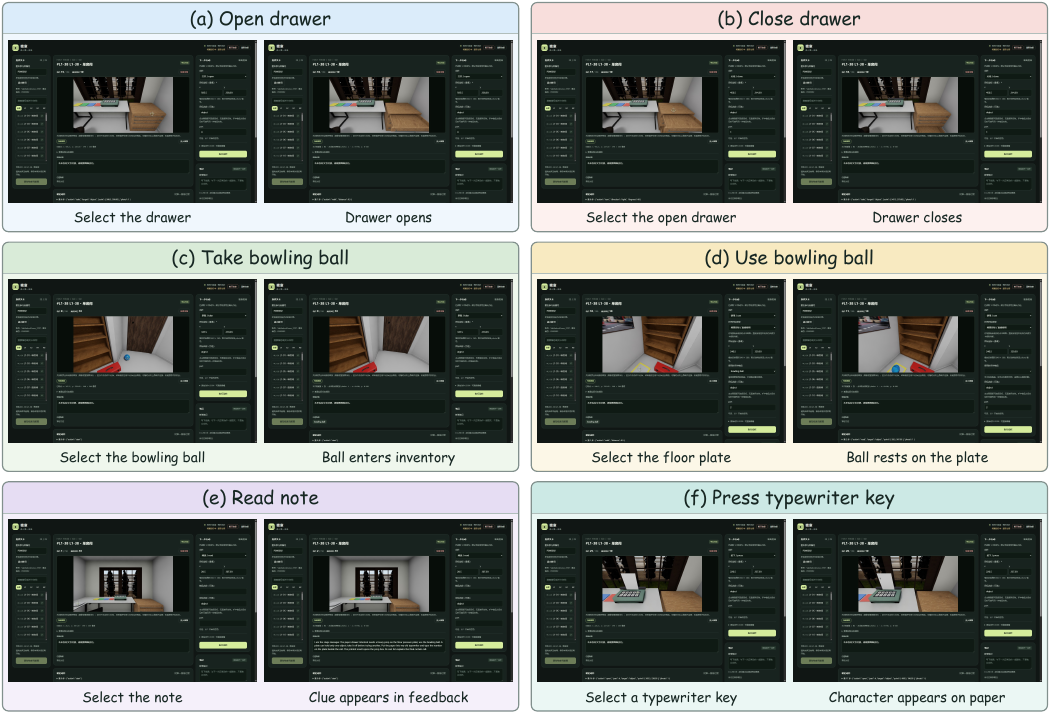}
  \captionsetup{skip=3pt}
  \caption{Examples of validation in the game.}
  \label{fig:supp-validation-actions}
\end{figure*}

\subsection{Interaction and Feedback}
\label{app:interaction-feedback}
We tested object interactions across the available actions, including opening, closing, and unlocking containers and doors, taking and using items, reading clues, and pressing controls. Each action was tested under valid conditions and conditions in which it should be rejected. The checks covered target selection, visibility, interaction distance, object state, and item--target compatibility. For successful actions, we examined both the immediate result and the information returned to the player. Reading had to return the correct content; taking an item had to update its availability in the scene and the inventory; and using items or operating controls had to produce the intended effect on the target. For rejected actions, the failure feedback had to accurately describe the reason for rejection without reporting success or producing its corresponding effect. We also compared the resulting environment state with the first-person observations and textual feedback returned after each action. Newly exposed objects, displayed information, and visible changes to mechanisms had to appear in the returned observation without an additional action to refresh the scene. Any inconsistency in execution, rendering, or feedback was corrected and the affected interaction was tested again.

\subsection{Clues and Reasoning}
\label{app:clues-reasoning}
From viewpoints accessible to players, we checked written and visual clues for legibility of the text, symbols, and other details needed to solve the puzzle. We checked that clues pointed to the intended objects through their content, appearance, or location. For multi-clue puzzles, we checked that the available information showed how to interpret and combine the clues, including any required matching or ordering. The review also covered whether the clues and object appearances gave the player a basis for choosing tools, targets, and operations. We checked that the required deductions could be made from the available clues, rather than relying on missing information or connections not established in the scene. Where such gaps were found, we revised the relevant clues or object appearances and checked the affected puzzle again.

\subsection{Task Dependencies and Solvability}
\label{app:dependencies-solvability}
We checked the dependencies among puzzles and verified that each level could be completed from its specified initial state. For dependent puzzles, we checked that the clues and items required by a later puzzle could be obtained through the preceding puzzles, and that solving those puzzles made the intended later operations available. We also attempted to proceed without completing the prerequisites to confirm that required steps could not be bypassed. Puzzles without dependencies were tested in different orders to check that completing one did not unnecessarily require completing another first. We then followed the reference solution from the starting location through to the exit using only the public action interface. Figure~\ref{fig:supp-validation-actions} shows examples of how players select action targets in this interface and what the game returns after each action. These playthroughs verified that the required clues and items were accessible, the puzzle solutions could be executed, and the exit could be opened to trigger completion. The reference solution documented one valid route rather than a mandatory sequence. Where other valid solutions existed, we tested them as well to confirm that they satisfied the puzzle conditions and allowed the level to be completed.

\section{Evaluation Metrics}
\label{app:evaluation-metrics}

\subsection{Task Metrics}
\label{app:task-metrics}
For a given model, let \(N\) denote the number of evaluated episodes, including both successful and unsuccessful episodes. ER, CC, PSR, and HTR are defined as proportions and reported as percentages.

\noindent\textbf{Escape Rate (ER).} ER measures the fraction of evaluated episodes in which the model successfully escapes. Let \(e_i=1\) if episode \(i\) reaches the level's escape condition and \(e_i=0\) otherwise. Then
\begin{equation}
\mathrm{ER}=\frac{1}{N}\sum_{i=1}^{N}e_i.
\label{eq:escape-rate}
\end{equation}

\noindent\textbf{Checkpoint Coverage (CC).} CC measures the average fraction of predefined checkpoints reached per episode, with full credit assigned to an escape. Let \(K_i\) denote the total number of checkpoints in episode \(i\), and \(k_i\) the number reached, counting each checkpoint at most once. Then
\begin{equation}
\mathrm{CC}=\frac{1}{N}\sum_{i=1}^{N}
\left[e_i+(1-e_i)\frac{k_i}{K_i}\right].
\label{eq:checkpoint-coverage}
\end{equation}

\noindent\textbf{Puzzle Solve Rate (PSR).} PSR measures the fraction of puzzles solved within each capability category. Let \(\mathcal{P}_c\) denote the set of evaluated puzzles assigned to category \(c\), and let \(s_p=1\) if puzzle \(p\)'s completion condition is satisfied and \(s_p=0\) otherwise. Then
\begin{equation}
\mathrm{PSR}_c=
\frac{\sum_{p\in\mathcal{P}_c}s_p}
{|\mathcal{P}_c|}.
\label{eq:puzzle-solve-rate}
\end{equation}

\noindent\begin{minipage}{\columnwidth}
\noindent\textbf{Hint Trigger Rate (HTR).} HTR measures the fraction of evaluated episodes in which an automatic hint is delivered. Let \(h_i=1\) if episode \(i\) receives a hint and \(h_i=0\) otherwise. Then
\begin{equation}
\mathrm{HTR}=\frac{1}{N}\sum_{i=1}^{N}h_i.
\label{eq:hint-trigger-rate}
\end{equation}
\end{minipage}

\noindent\textbf{Hinted Puzzle Solve Rate (HPSR).} HPSR measures the fraction of hinted puzzles that are subsequently solved. Let \(\mathcal{H}_c\subseteq\mathcal{P}_c\) denote the set of puzzles in capability category \(c\) that received a relevant hint. Using the solution indicator \(s_p\) defined above, we compute
\begin{equation}
\mathrm{HPSR}_c=
\frac{\sum_{p\in\mathcal{H}_c}s_p}
{|\mathcal{H}_c|}.
\label{eq:hinted-puzzle-solve-rate}
\end{equation}

\subsection{Interaction Metrics}
\label{app:interaction-metrics}
Object interactions include \texttt{read}, \texttt{take}, \texttt{open}, \texttt{close}, \texttt{press}, \texttt{unlock}, and \texttt{use}. For action \(a\), let \(r_a=1\) if the environment records its execution as successful and \(r_a=0\) otherwise. The following metrics are defined as proportions and reported as percentages.

\noindent\textbf{Interaction Success Rate (ISR).} ISR measures the average interaction success rate across evaluated episodes. Let \(N\) denote the number of evaluated episodes and \(\mathcal{I}_i\) the set of object-interaction attempts in episode \(i\). Then
\begin{equation}
\mathrm{ISR}=\frac{1}{N}\sum_{i=1}^{N}
\frac{\sum_{a\in\mathcal{I}_i}r_a}{|\mathcal{I}_i|}.
\label{eq:interaction-success-rate}
\end{equation}

\noindent\textbf{Take Success Rate (TSR).} TSR measures the fraction of take attempts recorded as successful by the environment. Let \(\mathcal{T}\) denote the set of \texttt{take} attempts across all evaluated episodes. Then
\begin{equation}
\mathrm{TSR}=\frac{\sum_{a\in\mathcal{T}}r_a}{|\mathcal{T}|}.
\label{eq:take-success-rate}
\end{equation}

\noindent\textbf{Use Success Rate (USR).} USR measures the fraction of attempts to use a held item on a target that are recorded as successful by the environment. Let \(\mathcal{U}\) denote the set of such \texttt{use} attempts across all evaluated episodes. Then
\begin{equation}
\mathrm{USR}=\frac{\sum_{a\in\mathcal{U}}r_a}{|\mathcal{U}|}.
\label{eq:use-success-rate}
\end{equation}

\subsection{Intent Metrics}
\label{app:intent-metrics}
\noindent\textbf{Take Intent--Outcome Consistency (TIOC).} TIOC measures how often a successful \texttt{take} action retrieves the intended object. Let \(\mathcal{T}^{+}\) denote successful \texttt{take} actions for which the intended and retrieved objects can be compared. Let \(c_a=1\) if the retrieved object matches the intended object, and \(c_a=0\) otherwise.
\begin{equation}
\mathrm{TIOC}=\frac{\sum_{a\in\mathcal{T}^{+}}c_a}{|\mathcal{T}^{+}|}.
\label{eq:take-intent-outcome-consistency}
\end{equation}

\noindent\textbf{Use Intent--Outcome Consistency (UIOC).} UIOC measures how often a successful \texttt{use} action applies the intended item to the intended target. Let \(\mathcal{U}^{+}\) denote successful \texttt{use} actions for which the intended and actual items and targets can be compared. Let \(c_a=1\) if both the item and the target match the model's intention, and \(c_a=0\) otherwise.
\begin{equation}
\mathrm{UIOC}=\frac{\sum_{a\in\mathcal{U}^{+}}c_a}{|\mathcal{U}^{+}|}.
\label{eq:use-intent-outcome-consistency}
\end{equation}

\noindent\textbf{Failure Awareness Rate (FAR).} FAR measures how often the model detects from the visual observation that its action failed. Let \(\mathcal{F}\) denote the evaluated failed actions. Let \(v_a=1\) if the model recognises from the visual observation that action \(a\) did not have the intended effect, and \(v_a=0\) otherwise.
\begin{equation}
\mathrm{FAR}=\frac{\sum_{a\in\mathcal{F}}v_a}{|\mathcal{F}|}.
\label{eq:failure-awareness-rate}
\end{equation}

\noindent\textbf{Action Adjustment Rate (AAR).} AAR measures how often the model adjusts its next action in response to a failure it noticed. Let \(\mathcal{R}=\{a\in\mathcal{F}:v_a=1\}\) denote the failures the model recognised. Let \(d_a=1\) if the model adjusts its next action in response to that failure, and \(d_a=0\) otherwise.
\begin{equation}
\mathrm{AAR}=\frac{\sum_{a\in\mathcal{R}}d_a}{|\mathcal{R}|}.
\label{eq:action-adjustment-rate}
\end{equation}

\subsection{Cost Metrics}
\label{app:cost-metrics}
\noindent\textbf{Average Steps (AS).} AS is the mean number of environment actions per evaluated episode. Let \(N\) count all evaluated episodes, successful or not, and \(a_i\) the environment actions counted in episode \(i\), excluding \texttt{recall} calls.
\begin{equation}
\mathrm{AS}=\frac{1}{N}\sum_{i=1}^{N}a_i.
\label{eq:average-steps}
\end{equation}

\noindent\textbf{Average Movement Steps (AMS).} AMS measures the mean number of movement actions per solved puzzle. Let \(\mathcal{S}\) denote the set of solved puzzles included in the step analysis, and let \(m_p\) be the number of movement actions attributed to puzzle \(p\) in the action log, including walking, turning, and adjusting the viewpoint. Then
\begin{equation}
\mathrm{AMS}=\frac{\sum_{p\in\mathcal{S}}m_p}{|\mathcal{S}|}.
\label{eq:average-movement-steps}
\end{equation}

\noindent\textbf{Average Interaction Steps (AIS).} AIS measures the mean number of interaction actions per solved puzzle. Let \(j_p\) be the number of interaction actions attributed to puzzle \(p\) in the action log, using the interaction types defined in Section~\ref{app:interaction-metrics}. Then
\begin{equation}
\mathrm{AIS}=\frac{\sum_{p\in\mathcal{S}}j_p}{|\mathcal{S}|}.
\label{eq:average-interaction-steps}
\end{equation}

\noindent\textbf{Token Consumption (TC).} TC measures the mean total number of input and output tokens per evaluated episode. Let \(t_i^{\mathrm{in}}\) and \(t_i^{\mathrm{out}}\) denote the recorded input and output token counts for episode \(i\), including those from \texttt{recall} requests. Table~\ref{tab:main_results} reports TC in thousands of tokens. Then
\begin{equation}
\mathrm{TC}=\frac{1}{N}\sum_{i=1}^{N}
\left(t_i^{\mathrm{in}}+t_i^{\mathrm{out}}\right).
\label{eq:token-consumption}
\end{equation}

\renewcommand{\thetable}{\alph{table}}

\section{Ablation Study}
\label{app:ablation-study}
We selected GPT-6-astra, GPT-6.1-terra, and Qwen-3.8-Max to span higher, intermediate, and lower baseline escape rates, respectively. Table~\ref{tab:coordmem-ablation} compares three settings: without CoordMem, with full memory, and with selectively provided memory. In the full setting, the puzzle-solving agent receives all the memory maintained by the memory agent. In the selective setting, the memory agent chooses what to pass on before each action.

\textbf{Whether full memory helped or hindered a model depended on how well it could identify which past observations mattered for its next action.} As an episode progressed, the record accumulated clues from different puzzles and actions tried at earlier steps. With the full record, Astra's escape rate rose from 72.9\% to 78.6\%. Both Terra and Qwen escaped less often with full memory than without CoordMem: Terra's escape rate fell from 49.9\% to 48.1\%, and Qwen's from 35.9\% to 32.0\%. This pattern suggests that when a model can pick out a relevant clue, the full record gives it useful evidence for deciding what to do next. When it struggles to make that distinction, unrelated entries can draw its attention away from the clue it needs and mislead it.

\textbf{For some models, finding the right clue in memory appears to be harder than using it to solve the puzzle.} Terra shows this most clearly. Without CoordMem, it solved 63.6\% of puzzles. Providing the full record lowered its solve rate to 60.5\%, whereas letting the memory agent select what to provide raised it to 71.0\%. In both settings, Terra still had to decide how to solve the puzzle. With full memory it also had to find the relevant observations in the record, whereas with selective memory the memory agent chose which observations to pass on. The benefit of selection extended across all models: each solved more puzzles and reached more checkpoints than it did without CoordMem.

\begin{table}[t]
\centering
\captionsetup{position=top,skip=4pt}
\caption{CoordMem ablation results by model.}
\label{tab:coordmem-ablation}
\begingroup
\small
\setlength{\tabcolsep}{2.2pt}
\renewcommand{\arraystretch}{1.10}
\begin{tabular*}{\columnwidth}{@{\extracolsep{\fill}}lrrrr@{}}
\toprule
\textbf{Memory provision} & \textbf{ER}$\uparrow$ & \textbf{CC}$\uparrow$ & \textbf{PSR}$\uparrow$ & \textbf{AS}$\downarrow$ \\
\midrule
GPT-6-astra w/o CoordMem & 72.9 & 87.3 & 83.0 & 130.3 \\
\hspace{1em}+ CoordMem, Full & 78.6 & 92.2 & \textbf{89.7} & \textbf{120.6} \\
\hspace{1em}+ CoordMem, Selective & \textbf{81.4} & \textbf{93.9} & 88.5 & 126.5 \\
\midrule
GPT-6.1-terra w/o CoordMem & \textbf{49.9} & 68.5 & 63.6 & \textbf{153.9} \\
\hspace{1em}+ CoordMem, Full & 48.1 & 66.5 & 60.5 & 160.6 \\
\hspace{1em}+ CoordMem, Selective & \textbf{49.9} & \textbf{75.6} & \textbf{71.0} & 162.6 \\
\midrule
Qwen-3.8-Max w/o CoordMem & 35.9 & 58.4 & 53.8 & 179.6 \\
\hspace{1em}+ CoordMem, Full & 32.0 & 59.7 & 55.6 & \textbf{178.1} \\
\hspace{1em}+ CoordMem, Selective & \textbf{40.0} & \textbf{65.1} & \textbf{60.1} & 181.9 \\
\bottomrule
\end{tabular*}
\endgroup
\end{table}

\section{Puzzle Format Comparison}
\label{app:puzzle-format-comparison}

\begin{figure*}[t]
\centering
\captionsetup{skip=3pt}
\includegraphics[width=\textwidth,trim=0 5bp 0 0,clip]{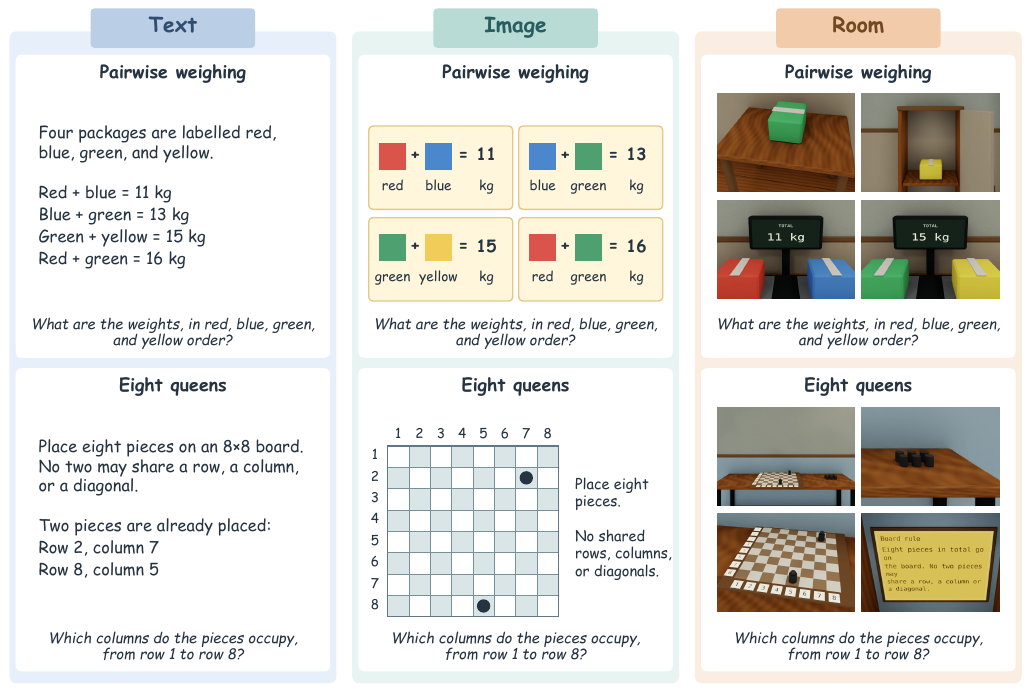}
\caption{Examples of puzzles presented as text, images, and escape rooms.}
\label{fig:supp-format-examples}
\end{figure*}

\noindent\textbf{Experimental setup.} We compared 35 math puzzles and 35 logic puzzles across three formats. Each puzzle had a text version, an image version, and a version implemented as an escape room. Figure~\ref{fig:supp-format-examples} shows examples of the same puzzles in these three formats. In the text and image versions, the model returned a final answer to the problem as presented. Each escape room contained a single puzzle. To complete the level, the model had to explore the scene to find the relevant clues, carry out the actions required by its solution, and open the exit. We used the same observation and interaction interface as in the main experiments. At each step, the model received a first-person view, its inventory and notes, and the most recent 10 steps with their observations and feedback. Each room episode allowed up to 50 environment actions and five recall calls.

\begingroup
\noindent\textbf{Results.} As shown in Figs.~\ref{fig:supp-math-formats} and~\ref{fig:supp-logic-formats}, models generally performed best on text, followed by images, and substantially worse in rooms. Text states the clues explicitly, whereas an image conveys them through the visual layout. In both formats, all the clues needed to solve the puzzle are presented together before the model gives its answer. In an escape room, the model must decide where to look, relate clues seen from different viewpoints, and use each new observation to choose its next action. Knowing the solution is therefore not enough: a model can still fail if it loses track of changes in the scene or cannot carry out the required sequence of actions.
\par\endgroup

\raggedbottom

\FloatBarrier

\noindent \begin{minipage}[t]{\dimexpr(\textwidth-\columnsep)/2\relax}
\centering
\captionsetup{skip=3pt}
\includegraphics[width=0.86\linewidth,trim=0 12bp 0 0,clip]{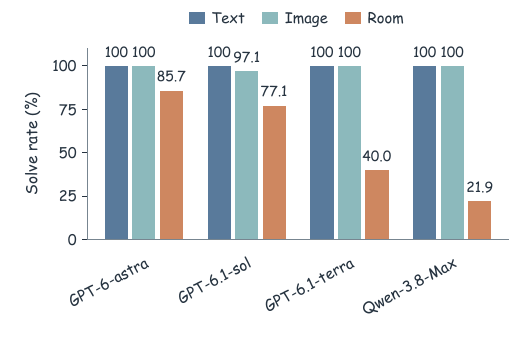}
\captionof{figure}{Solve rates of four models on math puzzles presented as text, images, or escape rooms.}
\label{fig:supp-math-formats}
\end{minipage}\hfill
\begin{minipage}[t]{\dimexpr(\textwidth-\columnsep)/2\relax}
\centering
\captionsetup{skip=3pt}
\includegraphics[width=0.86\linewidth,trim=0 12bp 0 0,clip]{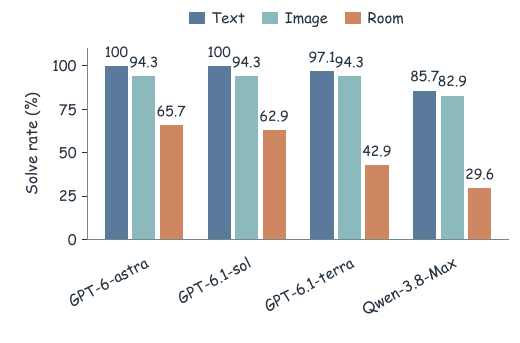}
\captionof{figure}{Solve rates of four models on logic puzzles presented as text, images, or escape rooms.}
\label{fig:supp-logic-formats}
\end{minipage}\par

\vspace{4pt}

\section{Case Study}
\label{app:case-study}
\noindent We selected GPT-6-astra, Claude Opus 5.5, and Qwen-3.8-Max to represent higher, intermediate, and lower overall benchmark performance, respectively. We selected one evaluation run per model on each of three levels. Figures~\ref{fig:case-maintenance-store}--\ref{fig:case-gauge-qwen} show the nine trajectories, grouped by level. Each marked position links the model's first-person view to its recorded reason for choosing the next action. The overhead maps are provided for the reader and were not shown to the models.\par

\vspace{6pt}
\noindent \begin{minipage}{\textwidth}
\centering
\includegraphics[width=\textwidth]{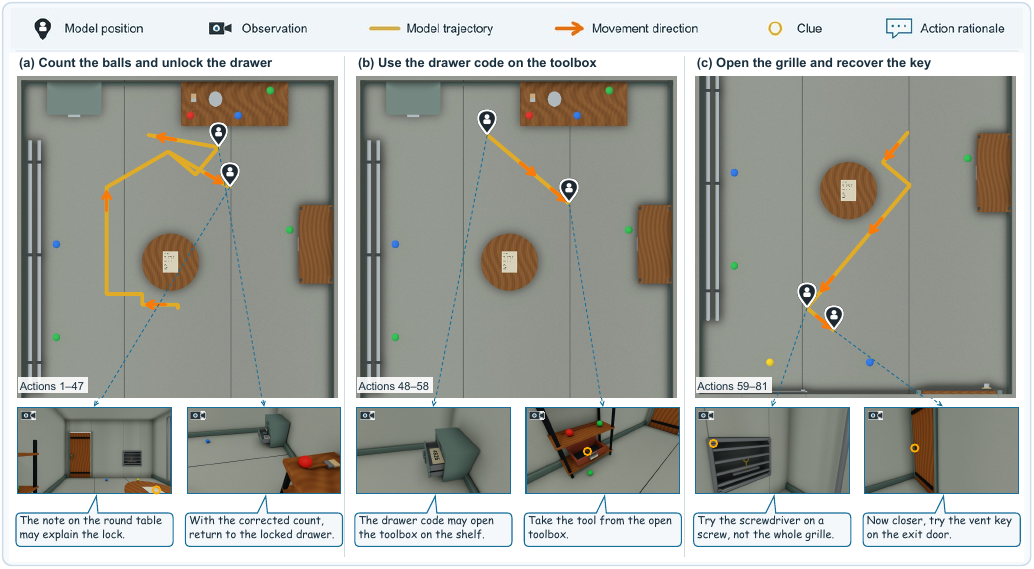}\par
\captionsetup{skip=1.5pt}
\captionof{figure}{GPT-6-astra's trajectory in the Maintenance Store level.}
\label{fig:case-maintenance-store}
\end{minipage}\par\vspace{5pt}
\noindent \begin{minipage}{\textwidth}
\centering
\includegraphics[width=\textwidth]{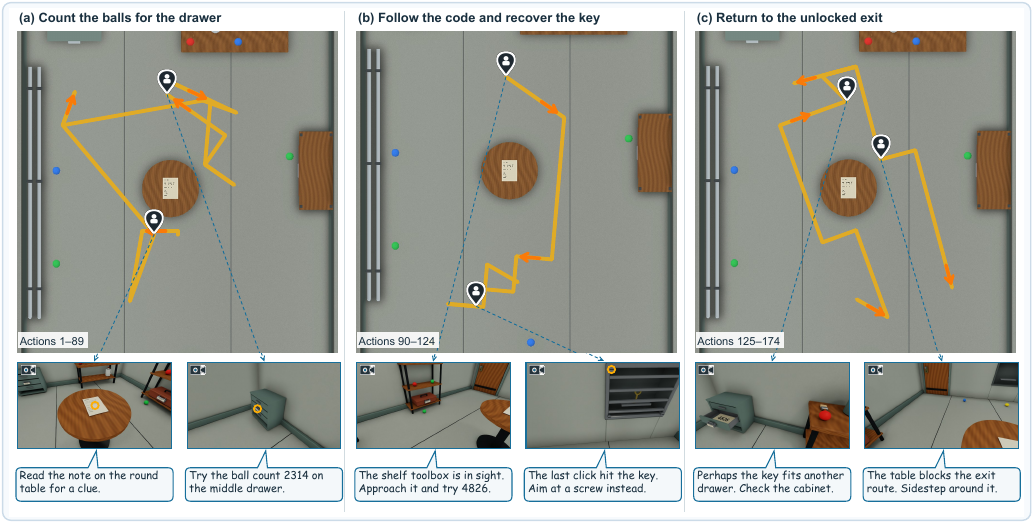}\par
\captionsetup{skip=1.5pt}
\captionof{figure}{Claude Opus 5.5's trajectory in the Maintenance Store level.}
\label{fig:case-maintenance-opus}
\end{minipage}\par
\noindent \begin{minipage}{\textwidth}
\centering
\includegraphics[width=\textwidth]{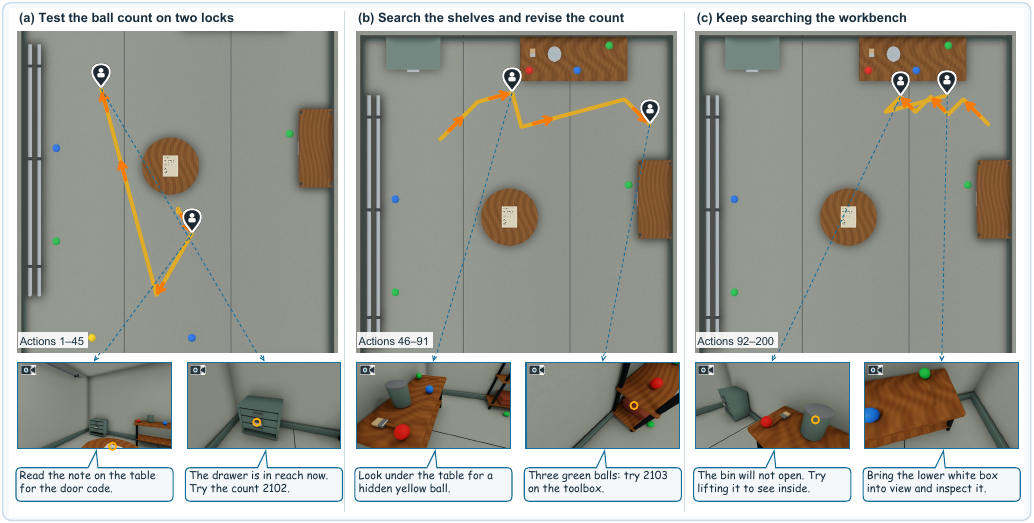}\par
\captionsetup{skip=1.5pt}
\captionof{figure}{Qwen-3.8-Max's trajectory in the Maintenance Store level.}
\label{fig:case-maintenance-qwen}
\end{minipage}\par\vspace{5pt}

\noindent 
\textbf{In the Maintenance Store, the models differed both in how they used the ball-count clue and in what they did once the exit was unlocked.} Astra spotted a fourth green ball, returned to the drawer with the revised count, and followed the code inside to a toolbox. It used the screwdriver to recover the exit key and escaped in 81 actions. Opus also solved the drawer code and recovered the key. Its route diverged after it used the key on the exit: unsure whether the lock had released, it went back to test the cabinet before returning to open the door on action 174. Qwen read the same counting rule but never opened the drawer. After its code was rejected, it kept searching the workbench and shelves for a yellow ball.

\par\vspace{3pt}

\noindent\begin{minipage}{\textwidth}
\centering
\includegraphics[width=\textwidth]{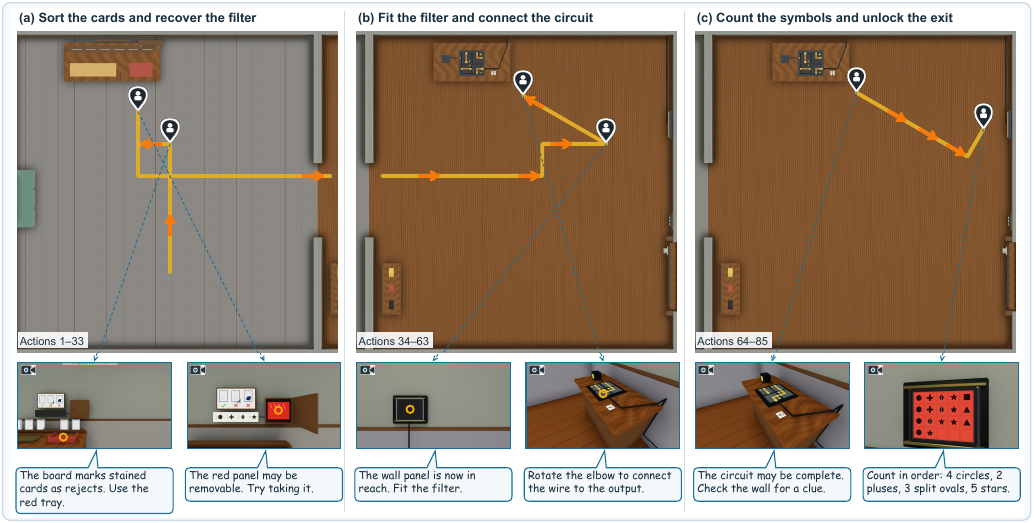}\par
\captionsetup{skip=1.5pt}
\captionof{figure}{GPT-6-astra's trajectory in the Pattern Screening level.}
\label{fig:case-pattern-screening}
\end{minipage}\par
\vspace{2pt}
\noindent\begin{minipage}{\textwidth}
\centering
\includegraphics[width=\textwidth]{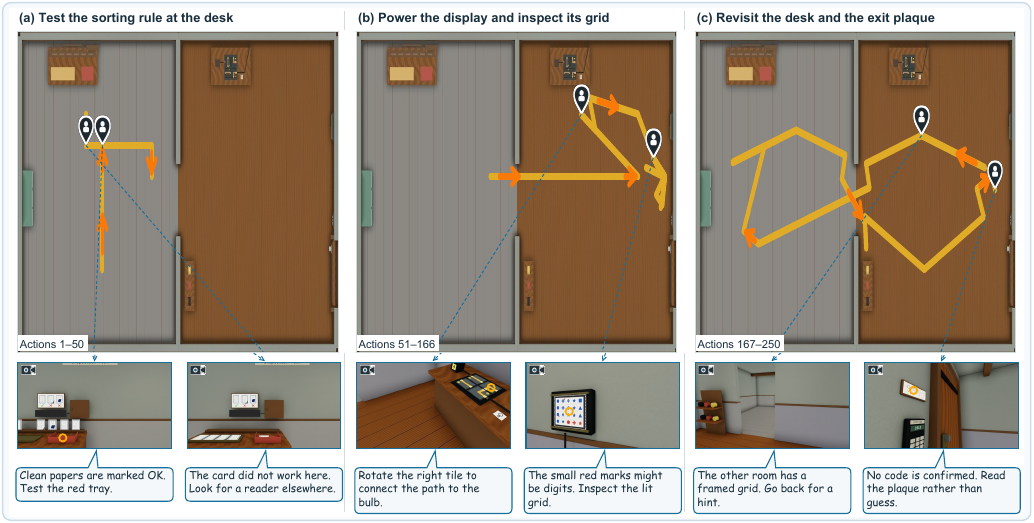}\par
\captionsetup{skip=1.5pt}
\captionof{figure}{Claude Opus 5.5's trajectory in the Pattern Screening level.}
\label{fig:case-pattern-opus}
\end{minipage}\par
\vspace{5pt}
\noindent\begin{minipage}{\textwidth}
\centering
\includegraphics[width=\textwidth]{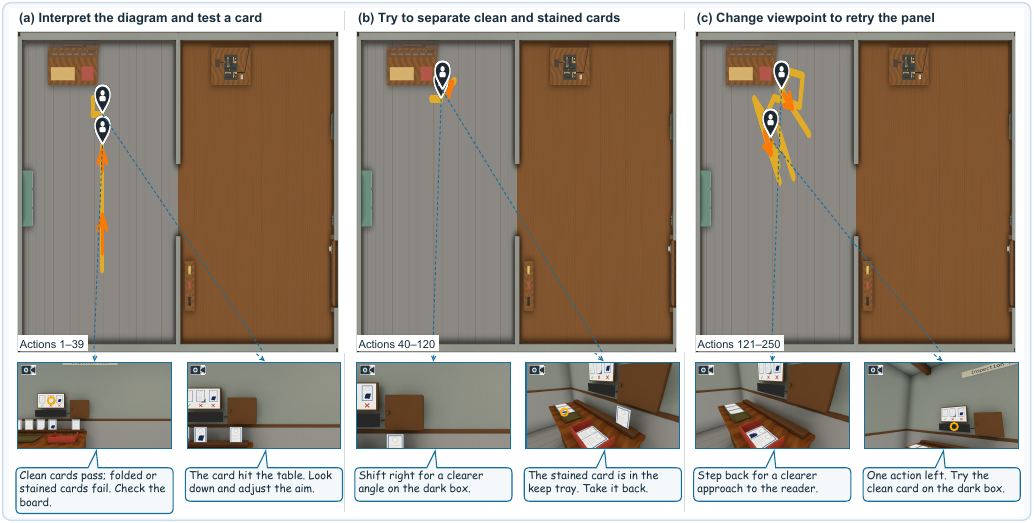}\par
\captionsetup{skip=1.5pt}
\captionof{figure}{Qwen-3.8-Max's trajectory in the Pattern Screening level.}
\label{fig:case-pattern-qwen}
\end{minipage}\par
\vspace{5pt}

\noindent \textbf{In Pattern Screening, what the models thought a card was for shaped where they went next (Figs.~\ref{fig:case-pattern-screening}--\ref{fig:case-pattern-qwen}).} Astra treated the cards as samples to sort. Completing the sort exposed a red filter, giving it a reason to enter the wiring room. There it fitted the filter, powered the display, and counted the symbols to obtain the exit code. Opus left the sorting desk for a different reason: after failing to use a card there, it went looking for a reader. It completed the circuit without the filter, then moved between the desk and the exit plaque trying to interpret the unfiltered display. Qwen likewise interpreted a dark panel as a reader, but stayed at the desk, repeatedly changing its aim and distance to try the card on that panel. Only Astra escaped.

\par\vspace{3pt}

\noindent\begin{minipage}{\textwidth}
\centering
\includegraphics[width=\textwidth]{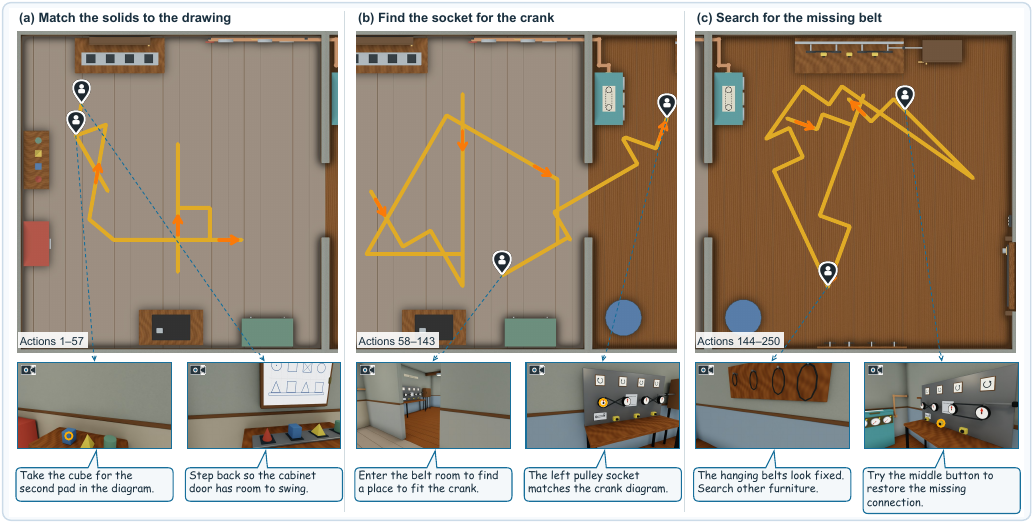}\par
\captionsetup{skip=1.5pt}
\captionof{figure}{GPT-6-astra's trajectory in the Gauge Workshop level.}
\label{fig:case-gauge-workshop}
\end{minipage}\par
\vspace{2pt}
\noindent\begin{minipage}{\textwidth}
\centering
\includegraphics[width=\textwidth]{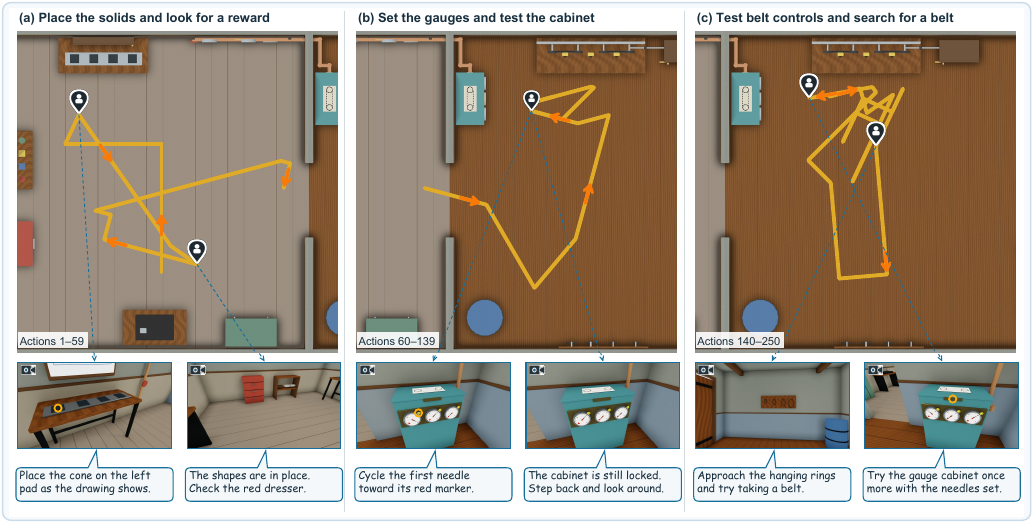}\par
\captionsetup{skip=1.5pt}
\captionof{figure}{Claude Opus 5.5's trajectory in the Gauge Workshop level.}
\label{fig:case-gauge-opus}
\end{minipage}\par

\noindent\begin{minipage}{\textwidth}
\centering
\includegraphics[width=\textwidth]{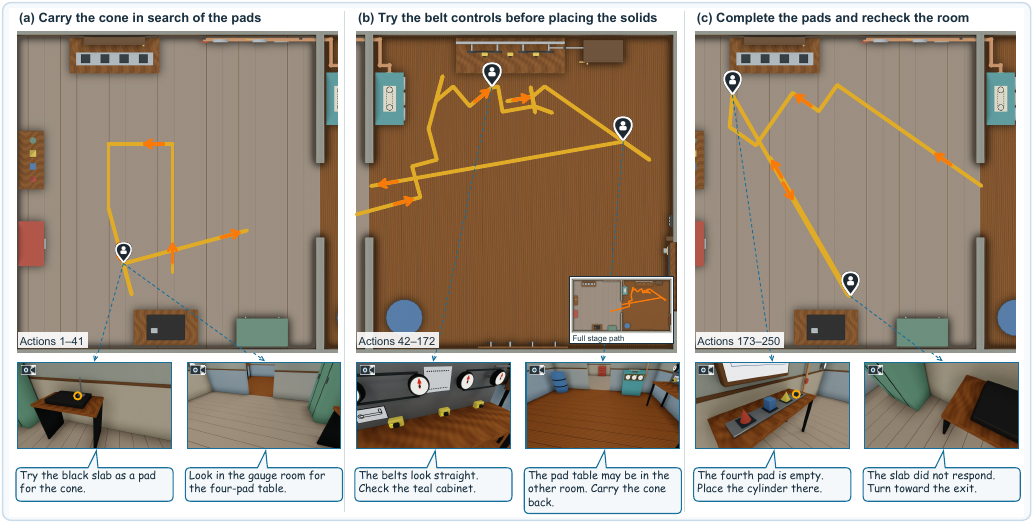}\par
\captionsetup{skip=1.5pt}
\captionof{figure}{Qwen-3.8-Max's trajectory in the Gauge Workshop level.}
\label{fig:case-gauge-qwen}
\end{minipage}\par

\noindent \textbf{In the Gauge Workshop, all three models used the full 250 actions, but they reached different points in the same puzzle sequence (Figs.~\ref{fig:case-gauge-workshop}--\ref{fig:case-gauge-qwen}).} Opus matched the four solids to the drawing by action 23, earlier than Astra, but then searched the dresser and the adjoining room without collecting the crank behind the drawing. Astra completed the arrangement on action 47. When the cabinet door could not swing open, it stepped back, opened the cabinet, and took the crank. It later fitted the crank to the pulley but never obtained the missing belt. Qwen carried the cone into the gauge room while still looking for the placement pads. It eventually returned to the correct table and completed the arrangement on action 206, but did not retrieve the crank before the budget ran out.

\end{document}